%% file: main.tex
\documentclass{article}

\usepackage{microtype}
\usepackage{graphicx}
\usepackage{subcaption}
\usepackage{booktabs}
\usepackage{hyperref}

\PassOptionsToPackage{sort&compress}{natbib}
\usepackage[preprint]{icml2026}
\setcitestyle{numbers,square,comma}
\makeatletter
\renewcommand{\printAffiliationsAndNotice}[1]{\global\icml@noticeprintedtrue}
\makeatother

\usepackage{amsmath}
\usepackage{amssymb}
\usepackage{mathtools}
\usepackage{amsthm}
\usepackage[normalem]{ulem}
\usepackage{enumitem}
\usepackage{cuted}
\usepackage{stfloats}
\hypersetup{hidelinks}

\makeatletter
\theoremstyle{plain}
\@ifundefined{theorem}{\newtheorem{theorem}{Theorem}[section]}{}
\@ifundefined{proposition}{\newtheorem{proposition}[theorem]{Proposition}}{}
\@ifundefined{corollary}{}{}

\@ifundefined{lemma}{\newtheorem{lemma}[theorem]{Lemma}}{}
\theoremstyle{definition}
\@ifundefined{definition}{}{}
\@ifundefined{assumption}{}{}
\theoremstyle{remark}
\@ifundefined{remark}{}{}
\@ifundefined{observation}{}{}
\@ifundefined{fact}{}{}
\theoremstyle{definition}
\@ifundefined{model}{}{}
\makeatother

\icmltitlerunning{Global Convergence of EM for Univariate Gaussian Mixtures with Free Weights}

\begin{document}
\twocolumn[
  \icmltitle{Global Convergence of EM for Univariate Gaussian Mixtures with Free Weights}
  \begin{center}
    {\bfseries Amnon Balanov \qquad Tamir Bendory\par}
    \vspace{5pt}
    {\small Department of Electrical and Computer Engineering,
    Technion---Israel Institute of Technology, Haifa 3200003, Israel\par}
    \vspace{3pt}
    {\small Correspondence: Amnon Balanov (\href{mailto:samnonb@campus.technion.ac.il}{samnonb@campus.technion.ac.il})\par}
  \end{center}
  \hypersetup{pdfauthor={Amnon Balanov and Tamir Bendory},pdfsubject={Gaussian mixture models and expectation-maximization}}
  \icmlkeywords{Gaussian mixture models, expectation-maximization, global convergence, likelihood landscape, finite-sample analysis}
  \vskip 0.15in
]

\begin{abstract}
Expectation-maximization (EM) for Gaussian mixtures with fixed weights can converge to suboptimal population local maxima, even when the components are well separated. Surprisingly, we show that treating the mixture weights as unknown, even when they are known, fundamentally changes the optimization landscape. For univariate Gaussian mixtures with known common variance, this form of overparameterization eliminates all suboptimal population local maxima, provided that the fitted model has at least as many components as the true mixture. Moreover, every suboptimal stationary point is a strict saddle, and population EM converges to the true density from every initialization with positive weights and distinct means. However, these global guarantees come with computational and statistical limitations. We construct a three-component mixture for which the number of iterations required to escape the vicinity of a suboptimal stationary point can grow exponentially in the squared separation between mixture components. Furthermore, despite the absence of suboptimal population local maxima, such maxima can emerge in the empirical likelihood unless the number of samples is exponentially large in the same squared separation.
\end{abstract}

\printAffiliationsAndNotice{}

\section{Introduction}

Gaussian mixture models (GMMs) are among the most widely used latent-variable models in statistics and machine learning, with a long history dating back to the work of Pearson in the late nineteenth century \cite{lindsay1995mixture,mclachlan2019finite,bishop2006pattern, heinrich2018strong,fruhwirth2006finite}.
Despite their simple formulation, Gaussian mixtures exhibit a remarkably rich optimization landscape: even when the components are well separated and the mixture weights are known, the population likelihood may have suboptimal local maxima that trap standard optimization algorithms \cite{jin2016,chen2024}. In this work, we investigate a seemingly counterintuitive approach to overcoming this difficulty: rather than exploiting the knowledge of the mixture weights, we deliberately treat them as unknown. Can enlarging the parameter space make the optimization problem easier?

In this work, we show that the answer is, perhaps surprisingly, affirmative for univariate Gaussian mixtures with known common variance and an arbitrary number of components. Specifically, we establish that freeing the mixture weights fundamentally changes the population likelihood landscape: when the fitted model has at least as many components as the true mixture, all suboptimal local maxima disappear, and every remaining suboptimal stationary point is a strict saddle. Moreover, the expectation-maximization (EM) algorithm~\cite{dempster1977}, the standard workhorse for fitting GMMs, exploits this favorable geometry: population EM converges to the true density from every initialization with positive weights and distinct means, without requiring any separation between the components. However, this additional flexibility does not necessarily make the estimation problem computationally or statistically easy. Through a three-component example, we show that both the characteristic number of EM iterations needed to escape the vicinity of a suboptimal stationary point and the number of samples needed to prevent its emergence as an empirical local maximum can grow exponentially in the squared separation between mixture components.

\begin{figure*}[t!]
\centering
\includegraphics[width=.8   \textwidth]{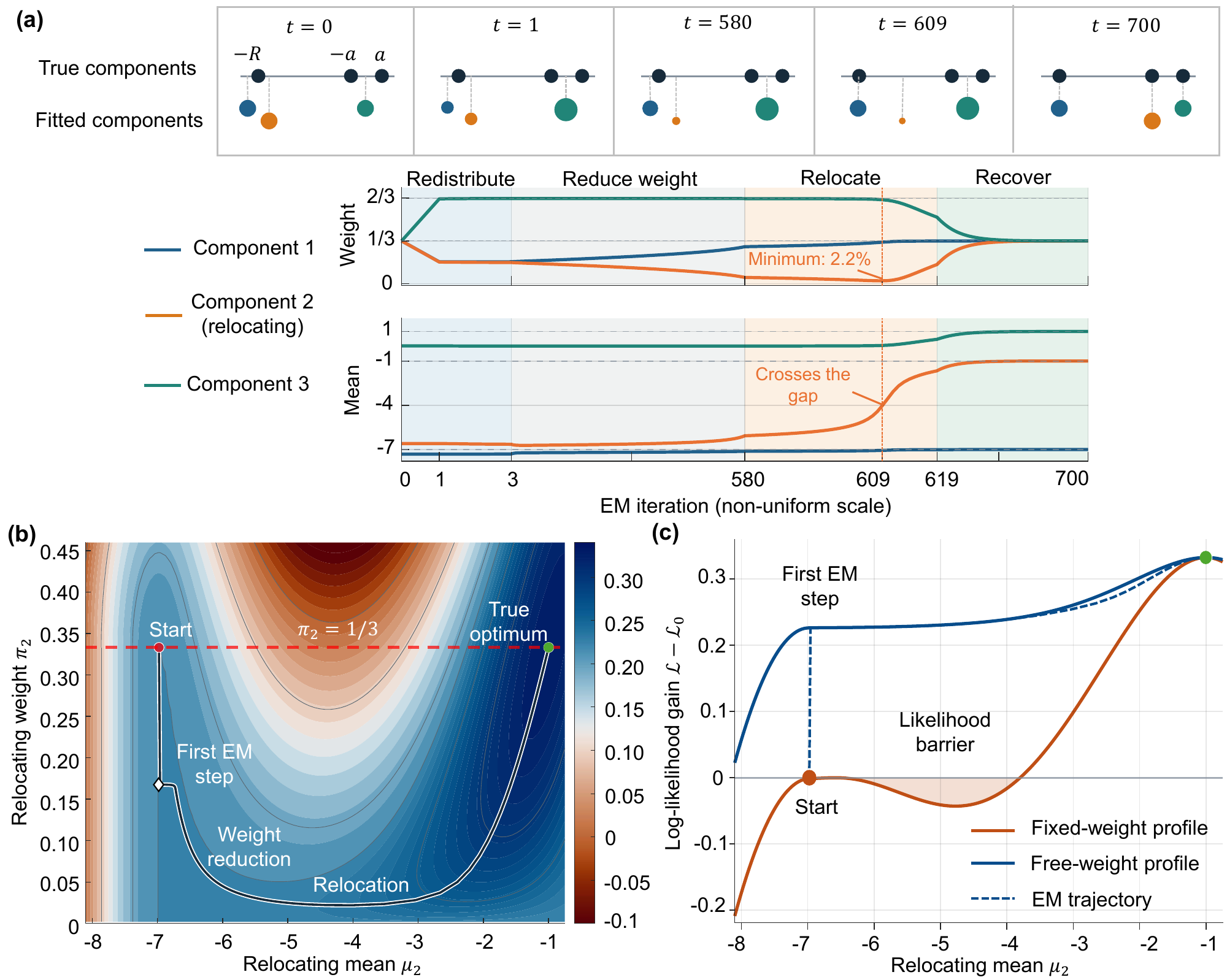} 
\caption{\textbf{The benefits of optimizing the mixture weights in population EM.}
    (a) Population EM dynamics for a ground-truth mixture with means $(-7,-1,1)$, unit variance, and uniform weights. EM is initialized at a suboptimal local maximum of the fixed-weight population log-likelihood~\eqref{eqn:fixed_weights}, with means approximately $(-7.309,-6.589,0.024)$ and uniform weights, where two fitted components account for the isolated true component and one accounts for the remaining two. With free weights, EM redistributes the weights, gradually reduces the weight of one component, relocates it across the low-density region, and recovers its weight. Marker sizes reflect the mixture weights.
    (b) Profile log-likelihood as a function of the relocating component's mean and weight, obtained by numerically optimizing the remaining parameters, with the EM trajectory overlaid. In contrast to (a), the initial means are obtained by slightly perturbing the two coincident means of a suboptimal saddle point of the free-weight population log-likelihood~\eqref{eqn:free_weights}, yielding approximately $(-6.986,-6.976,0.011)$, while the initial weights are uniform.
    (c) Comparison of the fixed- and free-weight profile log-likelihoods and the actual log-likelihood along the free-weight EM trajectory shown in (b). While the fixed-weight formulation exhibits a likelihood barrier, optimizing the weights allows EM to circumvent this barrier and converge monotonically in likelihood to the global maximum. The log-likelihood gain is defined as $\mathcal{L}-\mathcal{L}_0$, where $\mathcal{L}_0$ is the population log-likelihood evaluated at the suboptimal fixed-weight local maximum used to initialize EM in (a).
    All population expectations are evaluated by numerical integration. Further numerical details are provided in Appendix~\ref{app:experiments}.}
\label{fig:1}
\end{figure*}

\paragraph{Motivating example.} Following the construction of \citet{jin2016}, we consider the three-component Gaussian mixture (see Figure~\ref{fig:1}(a) for an illustration)
\begin{align}\label{eq:motivating_example}
    p^\star(y)
    =
    \frac{1}{3}\phi(y+R)
    +\frac{1}{3}\phi(y+a)
    +\frac{1}{3}\phi(y-a),
\end{align}
where $\phi(y)=(2\pi)^{-1/2}e^{-y^2/2}$ is the standard Gaussian density and $R\gg a>0$. The true mixture consists of an isolated component centered at $-R$ and two nearby components centered at $-a$ and $a$. As established by \citet{jin2016}, when the weights are fixed at their true values, the population likelihood admits, for sufficiently large $R$, a suboptimal local maximum with fitted parameters $\mu_1,\mu_2\approx -R$, and $\mu_3\approx 0$. In this configuration, two fitted components account for the isolated true component, assigning it approximately twice its true probability mass, while a single fitted component accounts for the two remaining true components, assigning them only half their true probability mass.

However, as we show in this work, when the mixture weights are optimized, EM escapes the suboptimal local maximum, as illustrated in Figure~\ref{fig:1}(a). Freeing the weights allows EM to correct the allocation of probability mass without initially relocating the components. One of the two left-hand components gradually absorbs the weight of the other, allowing the nearly weightless component to traverse the low-density region. As it approaches the true components on the right, its weight increases, eventually recovering the true mixture.

Figures~\ref{fig:1}(b) and (c) reveal the geometric mechanism: optimizing the weights creates a path around the likelihood barrier present in the fixed-weight formulation, allowing EM to monotonically increase the likelihood toward the global maximum. Thus, enlarging the parameter space creates ascent directions that are otherwise unavailable. In the following, we establish the generality of this phenomenon and characterize its computational and statistical limitations.

\subsection{Main Results}
We consider univariate Gaussian mixtures with a known common variance, normalized to one without loss of generality. The ground-truth density is given by
\begin{align}\label{eq:true_mixture}
    p^\star(y) =
    \sum_{j=1}^{K_\star}
    \pi_j^\star \phi(y-\mu_j^\star),
\end{align}
where $\mu_j^\star\in\mathbb{R}$ are the pairwise-distinct component means, and $\pi_j^\star>0$ are the mixture weights, satisfying $\sum_{j=1}^{K_\star}\pi_j^\star=1$. We fit the true density with a Gaussian mixture
\begin{align}\label{eq:model}
    q_\theta(y)=\sum_{j=1}^{K}\pi_j\phi(y-\mu_j),
\end{align}
where the number of fitted components $K$ is assumed to satisfy $K\geq K_\star$.

We denote $[K]=\{1,\ldots,K\}$ and define the parameter vector $\theta=(\mu,\pi)\in\Theta_K:=\mathbb{R}^K\times\mathcal{S}_K$, where $\mu$ and $\pi$ are the vectors of component means and weights, respectively, and $\mathcal{S}_K=\{\pi\in\mathbb{R}^K:\pi_j>0,\ \sum_{j=1}^K\pi_j=1\}$ is the open probability simplex. Thus, the fitted means $\{\mu_j\}_{j\in[K]}$ may coincide, while the fitted weights are strictly positive. Since the weights sum to one, the parameter space $\Theta_K$ has dimension $2K-1$. Unless stated otherwise, all stationary points and local maxima are considered with respect to $\Theta_K$. A strict saddle is a stationary point at which the log-likelihood has a direction of strictly positive curvature.

Given independent observations $Y_1,\ldots,Y_n\sim p^\star$, we define the population and empirical log-likelihoods as
\begin{align}
    \label{eqn:population_likelihood}
    \mathcal{L}(\theta)
    &=\mathbb{E}_{Y\sim p^\star}[\log q_\theta(Y)],\\
    \label{eqn:empirical_likelihood}
    \mathcal{L}_n(\theta)
    &=\frac{1}{n}\sum_{i=1}^n\log q_\theta(Y_i).
\end{align}
Since
\begin{align}
    \mathcal{L}_\star-\mathcal{L}(\theta)= D_{\mathrm{KL}}(p^\star\|q_\theta),
\end{align}
where $\mathcal{L}_\star=\mathbb{E}_{Y\sim p^\star}[\log p^\star(Y)]$ and $D_{\mathrm{KL}}$ denotes the Kullback-Leibler (KL) divergence, a parameter vector $\theta$ is a global maximizer of the population log-likelihood if and only if $q_\theta=p^\star$. When $K=K^\star$, the true parameters are uniquely determined up to permutation of the components. When $K>K^\star$, additional representations of the true density arise by splitting the weight of a true component among multiple fitted components sharing the same mean.

We distinguish between two optimization problems: \begin{align}
    \label{eqn:fixed_weights} &\text{Fixed weights:}\quad
    \max_{\boldsymbol{\mu}} \mathcal{L}(\boldsymbol{\mu},\bar{\boldsymbol{\pi}}),\\
    \label{eqn:free_weights} &\text{Free weights:}\quad
    \max_{\theta\in\Theta_K}\mathcal{L}(\theta),
\end{align}
where $\bar{\boldsymbol{\pi}}$ is a prescribed vector of positive mixture weights. When $K=K_\star$ and $\bar{\boldsymbol{\pi}}=\boldsymbol{\pi}^\star$, both formulations admit the same global optimum, but, as we show, their likelihood landscapes differ substantially.

\begin{theorem}[Informal]\label{thm:informal_general}
Consider the univariate Gaussian mixture model in \eqref{eq:true_mixture}-\eqref{eq:model} with $K_\star$ true components, $K\geq K_\star$ fitted components, and freely optimized mixture weights.
\begin{enumerate}[label=(\roman*),leftmargin=*]
    \item \underline{Likelihood landscape.} Every suboptimal stationary point of the population likelihood is a strict saddle. In particular, every local maximum is global (Theorem~\ref{thm:landscape}).

    \item \underline{Finiteness of stationary mixtures.}
    The number of distinct mixture densities corresponding to stationary points of the population log-likelihood is finite (Theorem~\ref{thm:stationary_finiteness}).

    \item \underline{Global convergence.} Population EM converges to the true density from every initialization with positive weights and pairwise-distinct means (Theorem~\ref{thm:global}).
\end{enumerate}
\end{theorem}

Our analysis is based on the fact that freeing the mixture weights introduces $K-1$ additional stationarity conditions. We express the stationarity conditions in terms of the zeros of a single-variable function and its derivative (see~\eqref{eq:doublezero}), where the additional conditions impose stronger restrictions on the multiplicity of its zeros.
Using two classical zero-counting results, the strong variation-diminishing property of the Gaussian kernel \citep{karlin1968} and the generalized Descartes rule \citep{jameson2006,lindsay1997oscillation}, we  show that every suboptimal stationary point has fewer distinct fitted means than the true mixture and is therefore a strict saddle when $K\geq K_\star$. Although this favorable geometry does not by itself guarantee global convergence of EM, we establish that population EM cannot converge to suboptimal stationary mixtures from initializations with positive weights and distinct means. 

Despite these global guarantees, optimizing the mixture weights does not necessarily make the estimation problem computationally or statistically easy. We demonstrate these limitations through the three-component mixture in \eqref{eq:motivating_example}, fitted with $K=3$ components. Both limitations arise from the same phenomenon: as $R$ increases while $a>0$ remains fixed, the isolated component becomes increasingly separated from the two nearby components, and EM becomes exponentially slower at escaping the vicinity of a suboptimal stationary point (see Figure~\ref{fig:1}(a)). We quantify this instability by $\Delta_R:=\lambda_R-1$, where $\lambda_R>1$ is the eigenvalue of the population EM Jacobian along the unstable direction. For the three-component mixture above, we show that
\begin{align}
    \Delta_R \asymp R \exp \left(-\frac{(R/2-a)^2}{2} \right)
\end{align}
as $R\to\infty$ with $a>0$ fixed.

\begin{theorem}[Informal]\label{thm:informal_limitations}
Consider the three-component mixture in \eqref{eq:motivating_example}, fitted with three components and freely optimized weights. 
\begin{enumerate}[label=(\roman*),leftmargin=*]
    \item \underline{Computational limitations.} The characteristic number of EM iterations required to escape the suboptimal stationary point scales as $T\asymp\Delta_R^{-1}$ (Theorem~\ref{thm:escape}).

    \item \underline{Statistical limitations.} Finite-sample fluctuations can turn the population saddle into a suboptimal empirical local maximum. In particular, ensuring that the corresponding empirical stationary point remains a strict saddle with probability tending to one requires $n\gg\Delta_R^{-2}$ (Theorem~\ref{thm:finite}).
\end{enumerate}
\end{theorem}

The formal statements are given in Sections~\ref{sec:global} and~\ref{sec:limitations}. Thus, the favorable population geometry does not prevent exponentially slow local EM dynamics or the emergence of suboptimal empirical local maxima. 

\subsection{Related work}

\paragraph{EM convergence and likelihood landscape.} 
Classical analyses of EM establish likelihood ascent and convergence to stationary points under suitable conditions \citep{dempster1977,wu1983,xujordan1996}. Modern analyses provide population and finite-sample convergence guarantees under local contraction conditions \citep{balakrishnan2017}, with global convergence results for two-component Gaussian mixtures \citep{xu2016,daskalakis2017,weinberger2022}. For mixtures with more components, convergence guarantees typically rely on separation and suitable initialization \citep{zhao2020,kwon2020,bing2026}. The question of whether the population likelihood admits suboptimal local maxima \citep{srebro2007} was answered affirmatively for mixtures with fixed weights by \citet{jin2016}, whose results were subsequently complemented by a structural characterization of such local maxima \citep{chen2024}.

\paragraph{Benefits of overparameterization.}
The benefits of treating known mixture weights as unknown were demonstrated by \citet{xu2018}, who established global convergence guarantees for symmetric two-component Gaussian mixtures and provided empirical evidence for more general mixtures. More recent studies investigate overparameterization through an increased number of fitted components. \citet{xu2024} establish global convergence of gradient EM with fixed weights when fitting a mixture to a single Gaussian, while \citet{zhou2025} establish global convergence of randomly initialized gradient EM for well-separated multicomponent mixtures under sufficient overparameterization, using gradient mean updates and approximately optimized weights. In contrast, our analysis concerns ordinary population EM for univariate Gaussian mixtures with freely optimized weights, without separation conditions or requiring an increase in the number of fitted components beyond the true number.

\paragraph{Computational and statistical limitations.}
Slow convergence of EM and its statistical implications have been studied extensively, particularly in singular, overspecified, and weakly separated mixtures \citep{dwivedi2020,wu2021,balanov2025emmra}. The interplay between population convergence dynamics, finite-sample instability, and statistical accuracy has been investigated more generally by \citet{ho2025instability}. Exponential slowdown has also been established for gradient EM under unfavorable initialization \citep{xu2024}. In contrast, our analysis focuses on the exponentially weak instability of suboptimal stationary points in an exactly specified mixture. We show that the same eigenvalue gap governs both the characteristic local escape timescale from a population saddle and the sample size required to prevent it from becoming an empirical local maximum.

\section{Preliminaries}
\label{sec:preliminaries}

\paragraph{Expectation-maximization.}
EM is a classical iterative method for maximum-likelihood estimation in latent-variable models \citep{dempster1977}. For Gaussian mixtures, each iteration alternates between computing the posterior probabilities of component membership (the E-step) and updating the mixture parameters (the M-step); see, e.g., \citet{xujordan1996}. Specifically, the responsibility of component $j$ for an observation $y$ is given by
\begin{align}\label{eq:resp}
    \gamma_j(y;\theta)
    =\frac{\pi_j\phi(y-\mu_j)}{q_\theta(y)}.
\end{align}
The population EM updates are given by
\begin{align}\label{eq:em}
    \mu_j^{(t+1)}
    &=
    \frac{\mathbb{E}_{Y\sim p^\star}[Y\gamma_j(Y;\theta^{(t)})]}
    {\mathbb{E}_{Y\sim p^\star}[\gamma_j(Y;\theta^{(t)})]},\\
    \pi_j^{(t+1)}
    &=\mathbb{E}_{Y\sim p^\star}[\gamma_j(Y;\theta^{(t)})].
    \nonumber
\end{align}
EM with fixed weights uses the same mean update but keeps $\pi_j^{(t+1)}=\bar{\pi}_j$. Empirical EM replaces the expectations by their sample averages.

We denote the population and empirical EM maps with free weights by $M,M_n:\Theta_K\to\Theta_K$, respectively. The population EM iterates satisfy $\theta^{(t+1)}=M(\theta^{(t)})$. We denote the Jacobian of the population EM map by
\begin{align}
    J(\theta)=DM(\theta)  \in\mathbb{R}^{(2K-1)\times(2K-1)}.
\end{align}
Let $\bar{\theta}$ be a stationary point of the population log-likelihood, which is also a fixed point of the population EM map, namely, $M(\bar{\theta})=\bar{\theta}$. In the neighborhood of $\bar{\theta}$, the local dynamics of EM are governed by the linearization
\begin{align}
    \theta^{(t+1)}-\bar{\theta} \approx J(\bar{\theta})(\theta^{(t)}-\bar{\theta}).
\end{align}
Let $\lambda_i\geq0$ and $v_i\in\mathbb{R}^{2K-1}$, $i\in[2K-1]$, denote the eigenvalues and corresponding eigenvectors of $J(\bar{\theta})$, respectively. Under the linearized dynamics, a perturbation along $v_i$ is scaled by $\lambda_i$ at each iteration. Thus, eigenvalues $\lambda_i<1$ correspond to locally attractive directions, eigenvalues $\lambda_i>1$ correspond to unstable directions, and $\lambda_i=1$ corresponds to directions that are neutral to first order \citep{xujordan1996}; see also Appendix~\ref{app:slow}.

\section{Population likelihood landscape and global convergence}
\label{sec:global}

\subsection{Stationarity conditions}

We first compare the stationarity conditions of the fixed- and free-weight formulations. Differentiating the population log-likelihood~\eqref{eqn:population_likelihood} with respect to the component means and, before imposing the simplex constraint, the weights gives
\begin{align}
    \partial_{\mu_j}\mathcal{L}(\theta)
    &=\mathbb{E}_{Y\sim p^\star}[\gamma_j(Y;\theta)(Y-\mu_j)],
    \label{eq:meanscore}\\
    \partial_{\pi_j}\mathcal{L}(\theta)
    &=\frac{\mathbb{E}_{Y\sim p^\star}[\gamma_j(Y;\theta)]}{\pi_j}.
    \label{eq:weightscore}
\end{align}
In the fixed-weight formulation, a stationary point must satisfy the $K$ equations
\begin{align}\label{eq:statmeans}
    \mathbb{E}_{Y\sim p^\star}[\gamma_j(Y;\theta)(Y-\mu_j)]=0,
    \qquad j\in[K].
\end{align}
When the weights are optimized subject to $\sum_{j=1}^{K}\pi_j=1$, the weight derivatives must equal a common Lagrange multiplier, which is readily shown to equal one. Hence, a stationary point must additionally satisfy
\begin{align}\label{eq:statweights}
    \mathbb{E}_{Y\sim p^\star}[\gamma_j(Y;\theta)]=\pi_j,
    \qquad j\in[K],
\end{align}
of which one equation is redundant.

Thus, freeing the weights increases the number of stationarity conditions from $K$ to $2K-1$. The additional conditions require that the weight of each component match the expected responsibility under the true distribution. Consequently, a stationary point of the fixed-weight formulation need not remain stationary when the weights are freed, opening new directions of ascent. These stationarity conditions coincide with the fixed-point equations of the respective population EM algorithms.

To understand how freeing the mixture weights affects the likelihood landscape, we seek a unified representation of the stationarity conditions with respect to both the means and the weights. As we show below, these conditions can be expressed in terms of the zeros and their multiplicities of a single-variable function, allowing us to exploit classical zero-counting results. To this end, we introduce the population counterpart of Lindsay's mixture gradient function \citep{lindsay1983,lindsay1983exponential},
\begin{align}\label{eq:G}
    G_\theta(x)= \mathbb{E}_{Y\sim p^\star} \left[\frac{\phi(Y-x)}{q_\theta(Y)}\right]-1.
\end{align}The derivatives of the population log-likelihood can be expressed as
\begin{align}
    \partial_{\mu_j}\mathcal{L}(\theta)
    &=\pi_j G_\theta'(\mu_j),\\
    \partial_{\pi_j}\mathcal{L}(\theta)
    &=1+G_\theta(\mu_j),
\end{align}
where $G_\theta'$ denotes differentiation with respect to $x$. Consequently, the stationarity conditions \eqref{eq:statmeans}-\eqref{eq:statweights} become
\begin{align}\label{eq:doublezero}
    G_\theta'(\mu_j)=0,\qquad G_\theta(\mu_j)=0,
    \qquad j\in[K].
\end{align}
While the fixed-weight formulation requires only that the fitted means be stationary points of $G_\theta$, the free-weight formulation additionally requires that $G_\theta$ vanish at these points. Thus, unless $G_\theta$ vanishes identically, each distinct fitted mean must be a zero of multiplicity at least two.

\subsection{Structure of suboptimal stationary points}
\label{sec:landscape}

Our landscape analysis rests on the connection between the stationarity conditions of the log-likelihood and the zeros of $G_\theta$. The following proposition is the key structural result.

\begin{proposition}[Structure of suboptimal stationary points]
\label{prop:stationary_structure}
For any number of fitted components $K\geq1$ (not necessarily $K\geq K_\star$), let $\theta$ be a stationary point of $\mathcal{L}$~\eqref{eqn:free_weights} with $q_\theta\neq p^\star$, and let $L$ denote the number of distinct fitted means. Then $L<K_\star$ and $G_\theta''(\mu_j)>0$ for every $j\in[K]$.
\end{proposition}

The proof of Proposition~\ref{prop:stationary_structure} relies on two classical zero-counting results: the strong variation-diminishing property of the Gaussian kernel \citep{karlin1968} and the generalized Descartes rule \citep{jameson2006,lindsay1997oscillation}. 

\begin{lemma}[Strong variation-diminishing property]
\label{lem:variation}
Write $N(f)$ for the number of real zeros of a nonzero analytic function, counted with multiplicity, and $S(f)$ for the number of sign changes of a real-valued function. For any nonzero continuous function $r$ of at most exponential growth with finitely many sign changes, the Gaussian convolution
\begin{align}
    (\phi*r)(x):=\int_{\mathbb{R}}\phi(x-y)r(y)\,\mathrm{d}y
\end{align}
satisfies
\begin{align}
    N(\phi*r)\leq S(r).
\end{align}
\end{lemma}

\begin{lemma}[Generalized Descartes rule]
\label{lem:descartes}
Consider an exponential polynomial
\begin{align}
    f(x)=\sum_{i=1}^{M}c_i e^{\lambda_i x},
    \qquad \lambda_1<\cdots<\lambda_M,
\end{align}
with nonzero real coefficients $c_i$. Then
\begin{align}
    N(f)\leq S(c_1,\ldots,c_M),
\end{align}
where $S(c_1,\ldots,c_M) =|\{i\in[M-1]:c_i c_{i+1}<0\}|$ denotes the number of sign changes between consecutive coefficients.
\end{lemma}

We use Lemma~\ref{lem:descartes} to bound the number of sign changes of the density difference $p^\star-q_\theta$, and Lemma~\ref{lem:variation} to translate this bound into an upper bound on the number of zeros of $G_\theta$. The additional stationarity conditions imposed by freeing the weights force this upper bound to be attained, thereby determining the zero structure of $G_\theta$.

\begin{proof}[Proof of Proposition~\ref{prop:stationary_structure}]
Let $\theta$ be a stationary point with $q_\theta\neq p^\star$, and let $m_1<\cdots<m_L$ denote the distinct fitted means.

\emph{Bounding the sign changes of the density difference.} Let $\omega_a$ denote the total weight of components sharing the mean $m_a$. Using the identity $\phi(y-\mu)=\phi(y)e^{\mu y-\mu^2/2}$, we obtain
\begin{align}
    \frac{p^\star(y)-q_\theta(y)}{\phi(y)}
    &=
    \sum_{j=1}^{K_\star}\pi_j^\star
    e^{\mu_j^\star y-(\mu_j^\star)^2/2}
    \nonumber\\
    &\quad-
    \sum_{a=1}^{L}\omega_a
    e^{m_a y-m_a^2/2}.
\end{align}
After combining terms with identical exponents, removing zero coefficients, and ordering the remaining terms by their exponents, the right-hand side is a nonzero exponential polynomial with at most $K_\star$ positive and $L$ negative coefficients. Its coefficient sequence therefore has at most $2L$ sign changes and, since it contains at most $K_\star+L$ terms, at most $K_\star+L-1$ sign changes. Since $\phi$ is strictly positive, Lemma~\ref{lem:descartes} implies that
\begin{align}\label{eq:sign_bound}
    S(p^\star-q_\theta)
    \leq N(p^\star-q_\theta)
    \leq\min\{2L,K_\star+L-1\}.
\end{align}

\emph{Bounding the zeros of the mixture gradient.} Since $\phi$ is symmetric and integrates to one, the mixture gradient in \eqref{eq:G} can be expressed as a Gaussian convolution:
\begin{align}
    G_\theta(x)
    &=\int_{\mathbb{R}}\phi(x-y)
    \frac{p^\star(y)-q_\theta(y)}{q_\theta(y)}\,\mathrm{d}y
    \nonumber\\
    &=\left[\phi*
    \left(\frac{p^\star-q_\theta}{q_\theta}\right)\right](x).
\end{align}
Since $p^\star$ and $q_\theta$ are finite Gaussian mixtures with a common variance and $q_\theta$ is strictly positive, the function $(p^\star-q_\theta)/q_\theta$ is continuous, nonzero, and of at most exponential growth. Moreover, it has the same sign changes as $p^\star-q_\theta$, whose number is finite by \eqref{eq:sign_bound}. Thus, Lemma~\ref{lem:variation} yields
\begin{align}
    N(G_\theta)
    \leq S\left(\frac{p^\star-q_\theta}{q_\theta}\right)
    =S(p^\star-q_\theta).
\end{align}

\emph{Saturation of the zero-counting bounds.} The stationarity conditions \eqref{eq:doublezero} require each distinct fitted mean to be a zero of multiplicity at least two of $G_\theta$. Combining this lower bound with the upper bounds derived using Lemmas~\ref{lem:descartes} and~\ref{lem:variation}, we obtain
\begin{align}\label{eq:zero_bound}
    2L\leq N(G_\theta)
    \leq S(p^\star-q_\theta)
    \leq\min\{2L,K_\star+L-1\}.
\end{align}
In particular, $2L\leq K_\star+L-1$, which implies $L<K_\star$, establishing the first claim.

Furthermore, \eqref{eq:zero_bound} forces the bounds to be saturated:
\begin{align}
    N(G_\theta)=S(p^\star-q_\theta)=2L.
\end{align}
Consequently, each distinct fitted mean is a zero of multiplicity exactly two, and $G_\theta$ has no other zeros.

\emph{Positive curvature of the mixture gradient.} Since $G_\theta$ has only zeros of even multiplicity, it has a constant sign away from its zeros. To determine this sign, observe that
\begin{align}
    \sum_{j=1}^{K_\star}\pi_j^\star
    G_\theta(\mu_j^\star)
    &=\int_{\mathbb{R}}\frac{(p^\star(y))^2}{q_\theta(y)}
    \,\mathrm{d}y-1 \nonumber\\
    &=\int_{\mathbb{R}}
    \frac{(p^\star(y)-q_\theta(y))^2}{q_\theta(y)}
    \,\mathrm{d}y>0,
\end{align}
where the strict inequality follows from $q_\theta\neq p^\star$. Hence,
\begin{align}\label{eq:mainpositive}
    \begin{aligned}
        G_\theta(x)&>0,\quad
        x\notin\{m_1,\ldots,m_L\},\\
        G_\theta''(m_a)&>0,\quad a\in[L].
    \end{aligned}
\end{align}
The second inequality follows because each $m_a$ is a zero of multiplicity exactly two and a strict local minimum of $G_\theta$. This establishes the second claim.
\end{proof}

\subsection{Population likelihood landscape}

By Proposition~\ref{prop:stationary_structure}, $K\geq K_\star$ forces coincident components at every suboptimal stationary point. We show that the positive curvature of $G_\theta$ at their means translates into positive likelihood curvature along splitting directions with fixed weights.

\begin{theorem}[Population likelihood landscape]
\label{thm:landscape}
Under the model in \eqref{eq:true_mixture}-\eqref{eq:model}, the following statements hold:
\begin{enumerate}[label=(\roman*),leftmargin=*]
    \item Every stationary point of $\mathcal{L}$ either represents $p^\star$ or is a strict saddle with $L<K_\star$ distinct fitted means. Thus, every local maximum of $\mathcal{L}$ is global.

    \item At every suboptimal stationary point, the Hessian of $\mathcal{L}$ has at least $K-L$ strictly positive eigenvalues.

\end{enumerate}
\end{theorem}

\begin{proof}
Let $\theta$ be a suboptimal stationary point of $\mathcal{L}$, and let $m_1<\cdots<m_L$ denote its distinct fitted means. By Proposition~\ref{prop:stationary_structure}, $L<K_\star$ and $G_\theta''(m_a)>0$ for every $a\in[L]$.

Let $\mathcal{I}_a=\{j:\mu_j=m_a\}$ denote the set of components sharing the mean $m_a$. Consider mean perturbations $v\in\mathbb{R}^K$ satisfying
\begin{align}
    \sum_{j\in\mathcal{I}_a}\pi_jv_j=0,
    \qquad a\in[L],
\end{align}
while keeping the weights fixed. Along these directions, the first-order change in the fitted density vanishes, and the corresponding second derivative of the log-likelihood is \citep{fukumizu2002}
\begin{align}\label{eq:curv}
    \left.\frac{\mathrm{d}^2}{\mathrm{d}t^2}
    \mathcal{L}(\boldsymbol{\mu}+tv,\boldsymbol{\pi})
    \right|_{t=0}
    =
    \sum_{a=1}^{L}G_\theta''(m_a)
    \sum_{j\in\mathcal{I}_a}\pi_jv_j^2.
\end{align}
By Proposition~\ref{prop:stationary_structure}, this quantity is strictly positive for every nonzero such perturbation. Since the $L$ constraints are linearly independent, the Hessian is positive definite on a $(K-L)$-dimensional subspace and therefore has at least $K-L$ strictly positive eigenvalues, establishing (ii).

Since $K\geq K_\star>L$, every suboptimal stationary point admits a direction of strictly positive curvature and is therefore a strict saddle. Consequently, every local maximum is global, establishing (i).
\end{proof}

\subsection{Finiteness of stationary mixtures}
\label{sec:finiteness}

The landscape characterization above establishes the structure of individual stationary points but does not determine how many distinct mixture densities they represent. We now show that this number is finite.

\begin{theorem}[Finiteness of stationary mixtures]
\label{thm:stationary_finiteness}
Under the ground-truth model~\eqref{eq:true_mixture}, the number of distinct mixture densities corresponding to stationary points of the population log-likelihood~\eqref{eqn:free_weights} is finite, regardless of the number of fitted components $K\geq 1$.
\end{theorem}

The theorem holds for any number of fitted components, including underspecified and overparameterized models, without separation or nondegeneracy assumptions. Its proof is given in Appendix~\ref{app:finiteness}. As shown in Appendix~\ref{app:stationary_convergence}, finiteness also implies that every population EM trajectory with positive initial weights converges to a single stationary mixing distribution.

\subsection{Global convergence of population EM}

The preceding results characterize the geometry of the population log-likelihood, but do not directly establish the convergence properties of EM. In particular, the absence of suboptimal interior local maxima does not preclude EM from converging to suboptimal stationary points or approaching the boundary of the parameter space. Although the finiteness result allows us to establish convergence to a stationary mixing distribution, we must still rule out suboptimal limits arising from the merging of initially distinct means or the vanishing of component weights, possibly accompanied by diverging means.
The following theorem establishes global convergence without imposing additional assumptions on the EM iterates. See Appendix~\ref{app:global} for the complete proof.

\begin{theorem}[Global convergence of population EM]
\label{thm:global}
Under the conditions of Theorem~\ref{thm:landscape}, for every initialization with positive weights and pairwise-distinct fitted means, population EM with free weights satisfies    \begin{align}\label{eq:global}
        \lim_{t\to\infty} D_{\mathrm{KL}}(p^\star\|q_{\theta^{(t)}})=0.
    \end{align}
Consequently, population EM attains the global maximum of the population log-likelihood in the limit. 
\end{theorem}
In particular, when $K=K_\star$, the fitted parameters converge to the true parameters up to permutation. When $K>K_\star$, the fitted mixture density converges to the true density, which need not have a unique parameter representation.

\section{Computational and statistical limitations}
\label{sec:limitations}
Although Theorem~\ref{thm:global} establishes global convergence of population EM, it does not provide a convergence rate or guarantee that the favorable population likelihood landscape is preserved in the finite-sample setting. At every suboptimal saddle point, the Jacobian of the population EM map necessarily has an eigenvalue $\lambda>1$, corresponding to an unstable direction. This eigenvalue determines the local rate at which EM amplifies perturbations along this direction and thus escapes the saddle point. When $\lambda$ is close to one, this  amplification is slow, a phenomenon we refer to as \emph{weak instability}. 

We show that this instability can be exponentially weak, with two important consequences: EM may require exponentially many iterations to escape the vicinity of a saddle point, and exponentially many samples may be required to prevent the saddle point from becoming a suboptimal local maximum of the empirical log-likelihood.

\begin{figure*}[t]
\centering\includegraphics[width=1.0\textwidth]{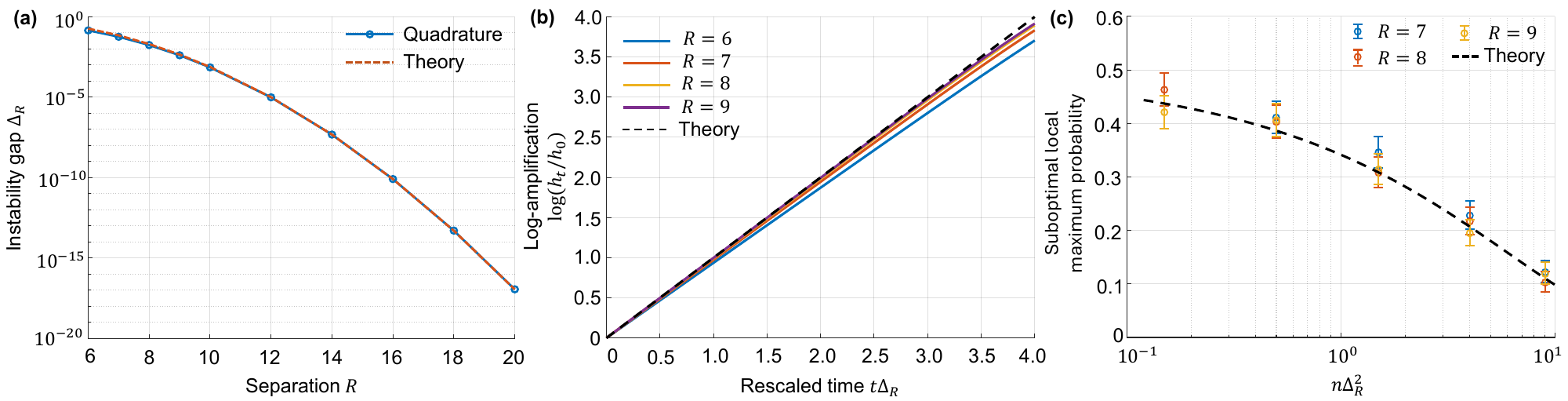}
\caption{\textbf{Computational and statistical limitations of optimizing the mixture weights.} (a) Population instability gap $\Delta_R=\lambda_R-1$. The numerically computed gap agrees with the asymptotic equivalent given by~\eqref{eq:gap}. (b) Log-amplification $\log(h_t/h_0)$ of a small initial perturbation along the unstable direction, where $h_t=\mu_2^{(t)}-\mu_1^{(t)}$. The trajectories collapse (as R increases) onto the theoretical prediction $\log(h_t/h_0)=t\Delta_R$ under the rescaled time $t\Delta_R$, demonstrating the characteristic iteration scale $\Delta_R^{-1}$. (c) Empirical probability that the corresponding stationary configuration becomes a suboptimal local maximum, plotted against the rescaled sample size $n\Delta_R^2$. The observed probabilities agree with the asymptotic prediction $\Phi(-\sqrt{n\Delta_R^2/6})$, where $\Phi$ is the standard Gaussian cumulative distribution function. Error bars indicate $95\%$ confidence intervals. Further numerical details are provided in Appendix~\ref{app:experiments}.}
\label{fig:numerics}
\end{figure*}

\subsection{Exponentially weak instability of suboptimal stationary points}
\label{sec:local_dynamics}

Motivated by \citet{jin2016}, we consider the three-component mixture in \eqref{eq:motivating_example}, with $a>0$ fixed and $R\to\infty$. We examine a configuration in which two fitted components represent the isolated true component and a single fitted component represents the remaining two, but, in contrast to \citet{jin2016}, we allow both the means and weights to be optimized. Specifically, we seek a stationary point $\theta_R$ of the form
\begin{align}\label{eq:dup}
    \begin{aligned}
        \boldsymbol{\mu}&=(\mu_{\mathrm{L}},\mu_{\mathrm{L}},\mu_{\mathrm{R}}),\\
        \boldsymbol{\pi}&=(w_{\mathrm{L}}/2,w_{\mathrm{L}}/2,1-w_{\mathrm{L}}),
    \end{aligned}
\end{align}
with two coincident means near $-R$ and a third near zero. The subscripts $\mathrm{L}$ and $\mathrm{R}$ refer to the left and right fitted locations, as illustrated in Figure~\ref{fig:1}(a). The corresponding density reduces to a two-component mixture
\begin{align}\label{eq:reduced_model}
    q_{\theta_R}(y)=w_{\mathrm{L}}\phi(y-\mu_{\mathrm{L}}) + (1-w_{\mathrm{L}})\phi(y-\mu_{\mathrm{R}}).
\end{align}
Since the first two fitted components share the same mean, we define their combined responsibility, namely, the sum of their individual responsibilities, by
\begin{align}\label{eq:tau}
    \tau(y)=\frac{w_{\mathrm{L}}\phi(y-\mu_{\mathrm{L}})}{q_{\theta_R}(y)}.
\end{align}
By \eqref{eq:statmeans}-\eqref{eq:statweights}, a configuration of form \eqref{eq:dup} is stationary if and only if
\begin{align}
     \mathbb{E}_{Y\sim p^\star}[\tau(Y)(Y-\mu_{\mathrm{L}})]&=0,\nonumber\\
     \mathbb{E}_{Y\sim p^\star}[(1-\tau(Y))(Y-\mu_{\mathrm{R}})]&=0,\nonumber\\
     \mathbb{E}_{Y\sim p^\star}[\tau(Y)]&=w_{\mathrm{L}}.\label{eq:reduced_stationarity}
\end{align}

As shown in Lemma~\ref{lem:unstable_eigenvalue}, at such a stationary point, the perturbation separating the two coincident means while keeping the remaining parameters fixed is an eigenvector of the population EM Jacobian, with eigenvalue
\begin{align}\label{eq:split}
    \lambda_R= \frac{\mathbb{E}_{Y\sim p^\star} [\tau(Y)(Y-\mu_{\mathrm{L}})^2]}{w_{\mathrm{L}}}.
\end{align}
Thus, the instability gap
\begin{align}
    \Delta_R&:=\lambda_R-1=G_{\theta_R}''(\mu_{\mathrm{L}})\nonumber\\
    &=\frac{\mathbb{E}[\tau(Y)((Y-\mu_{\mathrm{L}})^2-1)]}{w_{\mathrm{L}}}
    \label{eq:instability_gap}
\end{align}
quantifies how much this variance exceeds the assumed unit component variance. When $\Delta_R>0$, separating the coincident means increases the likelihood, and EM amplifies perturbations along this direction. The following proposition establishes that the resulting instability remains positive but becomes exponentially weak.

\begin{proposition}[Exponentially weak instability]
\label{prop:weak_instability}
For all sufficiently large $R$, the following statements hold:
\begin{enumerate}[label=(\roman*),leftmargin=*]
    \item There exists a suboptimal stationary point $\theta_R$ of the form \eqref{eq:dup}, satisfying
    \begin{align}
        (\mu_{\mathrm{L}}+R,\mu_{\mathrm{R}},w_{\mathrm{L}})
        \to(0,0,1/3)
        \quad\text{as }R\to\infty.
    \end{align}
    \item The population EM Jacobian $J(\theta_R)$ has exactly one unstable eigenvalue $\lambda_R>1$, associated with the direction separating the two coincident means. For fixed $a>0$, where $2a$ is the separation between the two nearby true components in \eqref{eq:motivating_example},
    \begin{align}\label{eq:gap}
        \Delta_R\sim\frac{\sqrt{\pi}}{8}R \exp\!\left(-\frac{(R/2-a)^2}{2}\right).
    \end{align}
\end{enumerate}
\end{proposition}

Figure~\ref{fig:numerics}(a) corroborates \eqref{eq:gap}; Appendix~\ref{app:slow} gives the proof and a geometric overview.

\subsection{Computational limitations: exponentially slow local dynamics}
\label{sec:slow}

As a direct consequence of Proposition~\ref{prop:weak_instability}, the exponentially small instability gap translates into exponentially slow local EM dynamics near the suboptimal stationary point. The following theorem quantifies the number of iterations required to amplify a perturbation along the unstable direction.
\begin{theorem}[Exponential local escape time]
\label{thm:escape}
For the suboptimal saddle point $\theta_R$ established in Proposition~\ref{prop:weak_instability}, the number of EM iterations $t_B(R)$ required to escape along the unstable direction associated with the eigenvalue in \eqref{eq:split}, by increasing the separation between the two nearly coincident means by a fixed factor $B>1$ under the linearized dynamics, satisfies
\begin{align}\label{eq:time}
    t_B(R)\sim \frac{8\log B}{\sqrt{\pi}R} \exp\!\left(\frac{(R/2-a)^2}{2}\right)
\end{align}
as $R\to\infty$ with $a>0$ fixed.
\end{theorem}

\begin{proof}
The linearized EM dynamics along the unstable eigenvector satisfy $h_{t+1}=(1+\Delta_R)h_t$. Consequently,
\begin{align}
    t_B(R)=
    \left\lceil\frac{\log B}{\log(1+\Delta_R)}\right\rceil
    \sim\frac{\log B}{\Delta_R}.
\end{align}
Substituting \eqref{eq:gap} yields the desired result.
\end{proof}

Thus, despite the global convergence guarantee of Theorem~\ref{thm:global}, the characteristic local escape time of population EM can grow exponentially in $R^2$ as $R\to\infty$ with $a>0$ fixed. Figure~\ref{fig:numerics}(b) corroborates this local time scale: the normalized mean separations $h_t/h_0$ for $R=6,7,8,9$ approximately collapse onto $\exp(t\Delta_R)$.

\subsection{Statistical limitations: finite-sample local maxima}
\label{sec:finite}

The exponentially weak instability established in Proposition~\ref{prop:weak_instability} also has statistical consequences: finite-sample fluctuations may reverse the sign of the instability gap, turning a population saddle into an empirical local maximum.

Let $Y_1,\ldots,Y_n$ be independent draws from $p^\star$, and let $(\widehat{\mu}_{\mathrm{L}}, \widehat{\mu}_{\mathrm{R}},\widehat{w}_{\mathrm{L}})$ denote a stationary point of the empirical log-likelihood for the two-component model in \eqref{eq:reduced_model}, near its population counterpart $(\mu_{\mathrm{L}},\mu_{\mathrm{R}},w_{\mathrm{L}})$. Duplicating its left component as in \eqref{eq:dup}, we obtain a stationary point of the three-component empirical log-likelihood whose instability gap, analogous to \eqref{eq:instability_gap}, is given by
\begin{align}\label{eq:emp-gap}
    \widehat{\Delta}_{n,R} = \frac{1}{n\widehat{w}_{\mathrm{L}}} \sum_{i=1}^n\widehat{\tau}(Y_i) \big[(Y_i-\widehat{\mu}_{\mathrm{L}})^2-1\big],
\end{align}
where $\widehat{\tau}$ is the empirical analogue of \eqref{eq:tau}. 

\begin{theorem}[Finite-sample emergence of suboptimal local maxima]
\label{thm:finite}
Under the conditions of Proposition~\ref{prop:weak_instability}, in the joint limit $n,R\to\infty$ with $a>0$ fixed, the following hold:
\begin{enumerate}[label=(\roman*),leftmargin=*]
    \item The empirical instability gap satisfies
    \begin{align}\label{eq:clt}
        \sqrt n(\widehat{\Delta}_{n,R}-\Delta_R)
        \Rightarrow\mathcal{N}(0,6).
    \end{align}

    \item If $n\Delta_R^2\to c\in[0,\infty]$, the probability that the duplicated empirical stationary point is a suboptimal local maximum converges to $\Phi(-\sqrt{c/6})$, where $\Phi$ is the standard Gaussian CDF and the limit is zero for $c=\infty$.
\end{enumerate}
\end{theorem}

The proof is given in Appendix~\ref{app:finite}. Thus, the characteristic sample size for preserving the population instability is
\begin{align}\label{eq:ncrit}
    n_{\mathrm{crit}}(R):=\Delta_R^{-2}
    \sim\frac{64}{\pi R^2}e^{(R/2-a)^2}.
\end{align}
The probability of the constructed suboptimal local maximum approaches $1/2$ when $n\ll n_{\mathrm{crit}}$ and zero when $n\gg n_{\mathrm{crit}}$. Figure~\ref{fig:numerics}(c) corroborates this transition across 15,000 simulated datasets. Additional numerical details for both figures are given in Appendix~\ref{app:experiments}.

\section{Discussion and outlook}
We have shown that freeing the mixture weights fundamentally changes the population likelihood landscape of univariate Gaussian mixtures, eliminating suboptimal interior local maxima and ensuring global convergence of population EM from positive-weight, distinct-mean initializations. Nevertheless, suboptimal stationary points can remain exponentially weakly unstable, leading to exponentially slow local EM dynamics and potentially becoming local maxima in finite samples. These results reinforce the fact that global convergence alone does not guarantee computational efficiency or statistical reliability, a phenomenon also observed in other latent-variable models, such as multi-reference alignment in the low-SNR regime \citep{balanov2025emmra}.

\paragraph{Future directions.}
First, extending our results to mixtures of one-parameter exponential families is promising, as the zero-counting and sign-change properties underlying our landscape analysis extend beyond Gaussian mixtures \citep{lindsay1983exponential,lindsay1997oscillation}. Establishing global convergence in this broader setting, however, requires additional arguments to control boundary behavior and unbounded EM trajectories.

Second, it remains to understand which of our results extend to higher-dimensional Gaussian mixtures, where the ordering and zero-counting arguments underlying our analysis no longer apply directly. In particular, it is of interest to determine whether other forms of overparameterization, such as optimizing the component covariances, can improve the likelihood landscape.  Third, our findings motivate the development of practical algorithms that overcome the computational and statistical limitations identified in this work. Promising directions include adaptive component splitting and merging \citep{fukumizu2002,ueda2000}, acceleration along weakly unstable directions using techniques such as natural gradient methods, and mechanisms for detecting and escaping suboptimal empirical local maxima. More broadly, this work is part of an effort to understand the interplay between the likelihood landscape, the dynamics of EM, and finite-sample effects in latent-variable models. 

\label{lastmain}
\clearpage

\bibliographystyle{unsrtnat}
\bibliography{references}
\clearpage
\appendix
\onecolumn
{\centering\section*{Appendix}\par}
\input{appendix}

\end{document}

%% file: appendix.tex
\paragraph{Appendix organization.} Appendix~\ref{app:preliminaries} establishes preliminary  properties of stationary mixtures and population EM. Appendix~\ref{app:finiteness} proves Theorem~\ref{thm:stationary_finiteness} on the finiteness of stationary mixing distributions. Building on this result, Appendix~\ref{app:stationary_convergence} establishes convergence of population EM to a single stationary mixing distribution for an arbitrary number of fitted components. Appendix~\ref{app:global} then proves convergence to the true mixing distribution (Theorem~\ref{thm:global}). Appendices~\ref{app:slow} and~\ref{app:finite} establish the computational and statistical limitations, respectively, and Appendix~\ref{app:experiments} provides additional numerical details. Throughout, all expectations are with respect to $Y\sim p^\star$ unless otherwise specified.

\section{Preliminaries}
\label{app:preliminaries}

\subsection{Notation}

Table~\ref{tab:appendix_notation} summarizes the main notation used throughout the appendix.
In the analysis of EM convergence, individual fitted components may merge or their weights may vanish asymptotically, while the corresponding mixture density converge. Therefore, it is useful to distinguish between convergence of the fitted parameters, and convergence of the mixture densities.
For a fitted parameter vector
$\theta=(\boldsymbol{\mu},\boldsymbol{\pi})\in\Theta_K$, as described in Section~\ref{sec:preliminaries}, we define the \emph{mixing distribution} and the corresponding \emph{mixture density} by
\begin{align}
    Q_\theta=\sum_{j=1}^K\pi_j\delta_{\mu_j}, \qquad
    q_\theta(y)=(\phi*Q_\theta)(y) = \sum_{j=1}^K\pi_j\phi(y-\mu_j).
    \label{eq:fitted_mixing_distribution}
\end{align}
Here, $\delta_x$ denotes the Dirac measure at $x$ (i.e., the point mass at $x$) and $\phi$ denotes the standard Gaussian density. The mixing distribution $Q_\theta$ is a discrete probability measure encoding the component means and weights, whereas the mixture density $q_\theta$ is the continuous probability density of the observations, obtained by convolving $Q_\theta$ with the Gaussian kernel. Since Gaussian convolution is injective, there is a one-to-one correspondence between mixing distributions and their associated mixture densities. 
Similarly, the \emph{true} mixing distribution and mixture density are
\begin{align}
    P^\star=\sum_{j=1}^{K_\star}\pi_j^\star\delta_{\mu_j^\star}, \qquad
    p^\star(y)=(\phi*P^\star)(y) = \sum_{j=1}^{K_\star}\pi_j^\star\phi(y-\mu_j^\star). \label{eq:true_mixing_distribution}
\end{align}

To make the dependence on the EM iteration $t$ explicit,
we write
\begin{align}
    Q_t=Q_{\theta^{(t)}} = \sum_{j=1}^K\pi_j^{(t)}\delta_{\mu_j^{(t)}}, \qquad
    q_t=\phi*Q_t.    \label{eq:em_mixing_distribution}
\end{align}
We use $\bar{Q}$ to denote the limit of a convergent sequence or subsequence of mixing distributions, and $\bar{q}=\phi*\bar{Q}$ for its corresponding mixture density. Similarly, $\bar{\mu}_j$ and $\bar{\pi}_j$ denote the limiting fitted means and weights, whenever these limits exist. We denote the EM operator on mixing distributions by $M_{\mathrm{mix}}$, defined in~\eqref{eq:em_mixing_operator}.

The representation in~\eqref{eq:fitted_mixing_distribution} allows multiple fitted components to share the same mean. Moreover, along the EM iterations, some component weights may vanish asymptotically. Consequently, the number of distinct support points of a mixing distribution may be smaller than the number of fitted components $K$. In particular, recall from Proposition~\ref{prop:stationary_structure} that every suboptimal stationary mixing distribution has strictly fewer than $K_\star$ distinct support points.
To distinguish fitted components from distinct support points, we represent a finitely supported mixing distribution as
\begin{align}
    Q=\sum_{\ell=1}^{L}\omega_\ell\delta_{m_\ell}, \qquad m_1<\cdots<m_L,
    \label{eq:support_representation}
\end{align}
where $\omega_\ell>0$, $\sum_{\ell=1}^L\omega_\ell=1$, and $\operatorname{supp}(Q)=\{m_1,\ldots,m_L\}$, with $L=|\operatorname{supp}(Q)|$. For $Q=Q_\theta$, we have $L\leq K$, and the aggregate weight at each support point is
\begin{align}
    \omega_\ell=\sum_{j:\,\mu_j=m_\ell}\pi_j.
    \label{eq:aggregate_weight}
\end{align}

\begin{table}[t]
    \centering
    \caption{Main notation used throughout the appendix.}
    \label{tab:appendix_notation}
    \footnotesize
    \renewcommand{\arraystretch}{1.10}
    \setlength{\tabcolsep}{4pt}
    \begin{tabular}{@{}ll@{\hspace{25pt}}ll@{}}
        \toprule
        \textbf{Symbol} & \textbf{Description} &
        \textbf{Symbol} & \textbf{Description} \\
        \midrule

        \multicolumn{2}{@{}l}{\textit{Mixing distributions}} &
        \multicolumn{2}{l@{}}{\textit{Mixture densities}} \\

        $P^\star$ & True mixing distribution &
        $p^\star$ & True mixture density \\

        $Q_\theta$ & Fitted mixing distribution &
        $q_\theta$ & Fitted mixture density \\

        $Q$ & Generic mixing distribution &
        $q$ & Density associated with $Q$ \\

        $Q_t$ & Mixing distribution at iteration $t$ &
        $q_t$ & Mixture density at iteration $t$ \\

        $\bar{Q}$ & Weak accumulation point or limit &
        $\bar{q}$ & Density associated with $\bar{Q}$ \\

        $\operatorname{supp}(Q)$ & Support of $Q$ &
        $\phi$ & Standard Gaussian density \\

        \midrule

        \multicolumn{2}{@{}l}{\textit{Mixture parameters}} &
        \multicolumn{2}{l@{}}{\textit{EM dynamics and convergence}} \\

        $K_\star$ & Number of true components &
        $W_q(x)$ & Multiplicative weight-update factor \\

        $K$ & Number of fitted components &
        $F_q(x)$ & Mean-update function \\

        $L$ & Number of distinct support points &
        $W_p(P,Q)$ & Wasserstein distance of order $p$ \\

        $\mu_j^\star,\pi_j^\star$ & True component mean and weight &
        $\Rightarrow$ & Weak convergence \\

        $\mu_j,\pi_j$ & Fitted component mean and weight &
        $x^+$ & Quantity after one EM iteration \\

        $m_\ell,\omega_\ell$ & Support point and its weight &
        $\bar{\mu}_j,\bar{\pi}_j$ & Limiting fitted mean and weight \\

        $\mu_j^{(t)},\pi_j^{(t)}$ & Mean and weight at iteration $t$ &
        $M_{\mathrm{mix}}$ & EM operator on mixing distributions \\

        \midrule

        \multicolumn{2}{@{}l}{\textit{Likelihood and zero counting}} &
        \multicolumn{2}{l@{}}{\textit{Indices}} \\

        $\mathcal{L}$ & Population log-likelihood  \\

        $\mathcal{L}_\star$ & Population log-likelihood at truth &
        $t$ & EM iteration index \\

        $G_q(x)$ & Mixture gradient function &
        $k$ & Sequence or subsequence index \\

        $N(f)$ & Number of real zeros with multiplicity &
        $i$ & Observation index \\

        $S(f)$ & Number of sign changes &
        $n$ & Sample size \\

        \bottomrule
    \end{tabular}
\end{table}

\subsection{Location of stationary means}

Recall the mixture gradient function $G_q$ in~\eqref{eq:G} (with $G_q=G_\theta$ whenever $q=q_\theta$) and the stationarity conditions~\eqref{eq:doublezero}.We next establish a geometric property of suboptimal stationary mixtures, which plays a key role in the proofs of finiteness of stationary mixing distributions and global convergence of population EM.

\begin{lemma}[Interlacing of true and fitted means]
\label{lem:interlacing}
Let
\begin{align}
    q(y)=\sum_{\ell=1}^{L}\omega_\ell\phi(y-m_\ell)
    \neq p^\star(y),
\end{align}
where $\omega_\ell>0$, $\sum_{\ell=1}^{L}\omega_\ell=1$, and $m_1<\cdots<m_L$. Suppose that the corresponding mixing distribution is stationary, namely, $G_q(m_\ell)=G_q'(m_\ell)=0$, for $\ell\in[L]$. Then there exist $L+1$ distinct true means satisfying
\begin{align}
    \mu_{j_{\ell-1}}^\star<m_\ell<\mu_{j_\ell}^\star,
    \qquad \ell\in[L].
\end{align}
In particular, $L<K_\star$ and
\begin{align}
    \min_{j\in[K_\star]}\mu_j^\star < m_1\leq m_L< \max_{j\in[K_\star]}\mu_j^\star.
\end{align}
\end{lemma}

\begin{proof}
As in the proof of Proposition~\ref{prop:stationary_structure}, we write $(p^\star-q)/\phi=\sum_{i=1}^M c_i e^{\lambda_i y}$ after combining coincident exponents and discarding zero coefficients, where $\lambda_1<\cdots<\lambda_M$. There are at most $L$ negative coefficients, each arising at a fitted mean. By stationarity and Lemmas~\ref{lem:variation} and~\ref{lem:descartes},
\[
    2L\leq N(G_q)\leq S(p^\star-q)
    \leq N(p^\star-q)\leq S(c_1,\ldots,c_M)\leq 2L.
\]
Thus the coefficient sequence has exactly $2L$ sign changes. It must contain exactly $L$ negative coefficients, one at each fitted mean, with a positive coefficient before the first, after the last, and between every consecutive pair of negative coefficients. Every positive coefficient arises at a true mean. Consequently, each of the $L+1$ open intervals determined by the fitted means contains at least one true mean, proving the claim.
\end{proof}

\subsection{Order and positivity preservation}

To describe the dynamics of individual fitted components, we define the multiplicative weight-update factor $W_q:\mathbb{R}\to(0,\infty)$ by
\begin{align}\label{eq:weight-update-fun}
    W_q(x) = 1+G_q(x) = \int_{\mathbb{R}}\phi(y-x) \frac{p^\star(y)}{q(y)}\,\mathrm{d}y,
\end{align}
and the mean-update function $F_q:\mathbb{R}\to\mathbb{R}$ by
\begin{align}\label{eq:mean-update-fun}
    F_q(x) = \frac{1}{W_q(x)} \int_{\mathbb{R}}y\phi(y-x) \frac{p^\star(y)}{q(y)}\,\mathrm{d}y.
\end{align}
Using these functions, the EM update rule \eqref{eq:em} can be expressed as
\begin{align}\label{eq:F}
    \pi_j^+=\pi_j W_q(\mu_j),
    \qquad
    \mu_j^+=F_q(\mu_j),
    \qquad j\in[K].
\end{align}

\begin{lemma}[Order and positivity preservation]
\label{lem:em_order}
For every finite Gaussian mixture $q$,
\begin{align}\label{eq:order}
    W_q(x)>0,\qquad F_q'(x)>0,
    \qquad x\in\mathbb{R}.
\end{align}
Consequently, population EM preserves positive weights and the ordering of fitted means at every finite iteration. Specifically, if $\pi_j^{(0)}>0$ for every $j\in[K]$, then $\pi_j^{(t)}>0$ for every $j\in[K]$ and $t\geq0$. Moreover, for every $i,j\in[K]$,
\begin{align}
    \operatorname{sign}(\mu_i^{(t)}-\mu_j^{(t)})
    =\operatorname{sign}(\mu_i^{(0)}-\mu_j^{(0)}),\qquad t\geq0.
\end{align}
\end{lemma}

\begin{proof}
Since $W_q(x)=\int_{\mathbb{R}}\phi(y-x)p^\star(y)/q(y)\,\mathrm{d}y$, it is strictly positive. Define the probability density
\begin{align}\label{eq:rho_qx}
    \rho_{q,x}(y)=\frac{\phi(y-x)p^\star(y)}{q(y)W_q(x)}.
\end{align}
Then $F_q(x)=\mathbb{E}_{Y\sim\rho_{q,x}}[Y]$. The ratio $p^\star/q$ grows at most exponentially in $|y|$, so the Gaussian kernel and its derivatives allows differentiation under the integral uniformly on compact intervals of $x$. Using $\partial_x\phi(y-x)=(y-x)\phi(y-x)$ gives
\begin{align}\label{eq:weight_mean_identity}
    W_q'(x)=W_q(x)(F_q(x)-x).
\end{align}
Differentiating the numerator in~\eqref{eq:mean-update-fun} using $\partial_x\phi(y-x)=(y-x)\phi(y-x)$ and applying the quotient rule gives
\begin{align}
    F_q'(x)
    &=\frac{1}{W_q(x)}
    \int_{\mathbb{R}}y(y-x)\phi(y-x) \frac{p^\star(y)}{q(y)}\,\mathrm{d}y -F_q(x)\frac{W_q'(x)}{W_q(x)}
    \nonumber\\    &=\mathbb{E}_{Y\sim\rho_{q,x}}[Y(Y-x)]
    -F_q(x)(F_q(x)-x)
    \nonumber\\    &=\mathbb{E}_{Y\sim\rho_{q,x}}[Y^2] -\left(\mathbb{E}_{Y\sim\rho_{q,x}}[Y]\right)^2
    \nonumber\\ &=\operatorname{Var}_{Y\sim\rho_{q,x}}(Y)>0, \label{eq:mean_update_variance}
\end{align}
where the second equality follows from~\eqref{eq:rho_qx} and~\eqref{eq:weight_mean_identity}, and the third uses $F_q(x)=\mathbb{E}_{Y\sim\rho_{q,x}}[Y]$. The strict inequality follows since $\rho_{q,x}$ is a strictly positive density. Thus $F_q$ is strictly increasing. Positivity of $W_q$ and strict monotonicity of $F_q$ imply the claimed preservation properties by~\eqref{eq:F} and induction.
\end{proof}

\subsection{Gaussian zero counting: Proof of Lemma~\ref{lem:variation}}
\label{app:gaussian_zero_counting}
For completeness, we provide a short direct proof for Lemma~\ref{lem:variation}.
For $r$ as in the lemma, write
\begin{align}
    (\phi*r)(x)=\phi(x)H(x),\qquad    H(x)=\int_{\mathbb{R}}e^{xy-y^2/2}r(y)\,\mathrm{d}y.
\end{align}
By the analyticity of Gaussian convolution for functions of at most exponential growth, $\phi*r$ is real analytic, and hence so is $H$. 
We prove the bound by induction on $s=S(r)$.

\emph{Base case ($s=0$).}
Since $r$ is nonzero and has a constant sign wherever nonzero, and the Gaussian kernel is strictly positive, $H$ has no zeros. Hence, $N(\phi*r)=N(H)=0$.

\emph{Induction step.}
Let $s\geq1$, and assume that for every nonzero continuous function $\tilde{r}$ of at most exponential growth with at most $s-1$ sign changes, $\phi*\tilde{r}$ is not identically zero and
\begin{align}
    N(\phi*\tilde{r})\leq S(\tilde{r}).    \label{eq:variation_induction}
\end{align}
Now, let $r$ satisfy $S(r)=s$. Choose a sign-change
location $b$ separating two successive sign intervals of $r$, and define $r_b(y)=(y-b)r(y)$. Then $r_b$ is continuous, nonzero, of at most exponential growth, and satisfies $S(r_b)=s-1$.
Moreover,
\begin{align}
    \frac{\mathrm{d}}{\mathrm{d}x} \big(e^{-bx}H(x)\big) =e^{-bx}\int_{\mathbb{R}} e^{xy-y^2/2}r_b(y)\,\mathrm{d}y =\frac{e^{-bx}}{\phi(x)}(\phi*r_b)(x).    \label{eq:variation_derivative}
\end{align}
Since the derivative in~\eqref{eq:variation_derivative} is not identically zero, neither is $H$. By the induction hypothesis~\eqref{eq:variation_induction}, $\phi*r_b$ is not identically zero and $N(\phi*r_b)\leq S(r_b)=s-1$.
Since the multiplicative factor in \eqref{eq:variation_derivative} never vanishes, we obtain
\begin{align}
    N\left(\frac{\mathrm{d}}{\mathrm{d}x} \big(e^{-bx}H(x)\big)\right) = N(\phi*r_b)\leq s-1. \label{eq:variation_derivative_bound}
\end{align}
 By Rolle's theorem, including multiplicities, and~\eqref{eq:variation_derivative_bound},
\begin{align}
    N(e^{-bx}H(x)) \leq N\left(\frac{\mathrm{d}}{\mathrm{d}x} \big(e^{-bx}H(x)\big)\right)+1 \leq s.
\end{align}
Since the exponential and Gaussian factors never vanish,
\begin{align}
    N(\phi*r)=N(H)=N(e^{-bx}H(x)) \leq s=S(r).
\end{align}
This completes the induction.

\section{Proof of Theorem~\ref{thm:stationary_finiteness}:
Finiteness of stationary mixing distributions}
\label{app:finiteness}

\subsection{Proof of Theorem~\ref{thm:stationary_finiteness}}

By Proposition~\ref{prop:stationary_structure}, every stationary mixing distribution other than $P^\star$ has fewer than $K_\star$ support points. Thus, it suffices to establish finiteness of the stationary mixing distributions with exactly $L$ support points, for each $1\leq L<K_\star$.

For a fixed $L$, we define the open parameter domain
\begin{align}
    \Omega_L = \left\{ (\boldsymbol{\omega},\boldsymbol{m}) \in(0,\infty)^L\times\mathbb{R}^L: \sum_{\ell=1}^L\omega_\ell=1,\quad m_1<\cdots<m_L \right\}.
\end{align}
Namely, $\Omega_L$ is the open subset of the $(2L-1)$-dimensional affine space defined by $\sum_{\ell=1}^L\omega_\ell=1$. For each parameter vector $\theta=(\boldsymbol{\omega},\boldsymbol{m})\in\Omega_L$, we write
\begin{align}
    q(y)=\sum_{\ell=1}^{L}\omega_\ell\phi(y-m_\ell).
\end{align}
Since the support points are ordered and distinct, every mixing distribution with exactly $L$ support points admits a unique representation in $\Omega_L$. The stationary mixing distributions with exactly $L$ support points are therefore uniquely represented by
\begin{align}
    \mathcal{C}_L= \left\{ (\boldsymbol{\omega},\boldsymbol{m})\in\Omega_L: G_q(m_\ell)=G_q'(m_\ell)=0,\ \ell\in[L] \right\},
    \label{eq:stationary_set}
\end{align}
where the mixture gradient function $G_q$ is defined in~\eqref{eq:G} and the stationarity conditions are given in~\eqref{eq:doublezero}.  Our aim is to establish that $|\mathcal{C}_L|<\infty$ for every $1\leq L<K_\star$.

We first establish two properties of $\mathcal{C}_L$ that are essential to the finiteness proof. Lemma~\ref{lem:stationary_analyticity} shows that the equations defining $\mathcal{C}_L$ are jointly real analytic in the weights and support points, implying that $\mathcal{C}_L$ is a real analytic subset of $\Omega_L$. Lemma~\ref{lem:stationary_compactness} shows that $\mathcal{C}_L$ is a compact subset of $\Omega_L$. 

\paragraph{Real analyticity of the stationary equations.}

The first property we exploit is that $\mathcal{C}_L$ is a real analytic set. To establish this property for the stationary equations, we collect the $2L$ equations into a single map $\Psi:\Omega_L\to\mathbb{R}^{2L}$, defined by
\begin{align}
    \Psi(\boldsymbol{\omega},\boldsymbol{m}) =
    \begin{pmatrix}
        (G_q(m_\ell))_{\ell=1}^{L}\\        (G_q'(m_\ell))_{\ell=1}^{L}
    \end{pmatrix}.
    \label{eq:stationary_analytic_map}
\end{align}
The following lemma establishes that this map is jointly real analytic in all the fitted parameters. The proof is given in Appendix~\ref{app:stationary_analyticity}.

\begin{lemma}[Analyticity of $\mathcal{C}_L$]
\label{lem:stationary_analyticity}
For every $1\leq L<K_\star$, the map $\Psi:\Omega_L\to\mathbb{R}^{2L}$ defined in~\eqref{eq:stationary_analytic_map} is jointly real analytic in the weights $\boldsymbol{\omega}$ and support points $\boldsymbol{m}$. Moreover, the stationary set $\mathcal{C}_L$ is
\begin{align}
    \mathcal{C}_L = \Psi^{-1}(0)
    =
    \left\{
    \theta\in\Omega_L:\Psi(\theta)=0
    \right\}.
\end{align}
Consequently, $\mathcal{C}_L$ is a real analytic subset of $\Omega_L$.
\end{lemma}

\paragraph{Compactness of stationary sets.}
Having established that $\mathcal{C}_L$ is relatively closed in $\Omega_L$, it remains to show that $\mathcal{C}_L$ is bounded and cannot accumulate at the boundary of $\Omega_L$ through vanishing weights or merging support points. Together, these properties establish compactness of $\mathcal{C}_L$. The proof is given in Appendix~\ref{app:stationary_compactness}.

\begin{lemma}[Compactness of $\mathcal{C}_L$]
\label{lem:stationary_compactness}
For every $1\leq L<K_\star$, the set $\mathcal{C}_L$ is a compact subset of $\Omega_L$.
\end{lemma}

\paragraph{Uniqueness given an extreme support point.}

Compactness and real analyticity alone do not imply finiteness (for example, a circle is a compact and real analytic set, but of course is not finite). The third step is to establish an additional structural restriction on $\mathcal{C}_L$. Using the same zero-counting arguments as in Proposition~\ref{prop:stationary_structure}, we show that a suboptimal stationary mixing distribution is uniquely determined by either of its extreme support points. The proof is given in Appendix~\ref{app:stationary_extreme_uniqueness}.

\begin{lemma}[Uniqueness given an extreme support point]
\label{lem:stationary_extreme_uniqueness}
Let $Q_1,Q_2\neq P^\star$ be stationary mixing distributions. If
\begin{align}
    \min\operatorname{supp}(Q_1)
    =\min\operatorname{supp}(Q_2),
\end{align}
then $Q_1=Q_2$. The same conclusion holds if their largest support points coincide.
\end{lemma}

In particular, the real analytic coordinate projection $f:\Omega_L\to\mathbb{R}$, defined by $(\boldsymbol{\omega},\boldsymbol{m})\mapsto m_1$ is injective on $\mathcal{C}_L$. Thus, although a mixing distribution with $L$ support points has $2L-1$ free parameters, a suboptimal stationary mixing distribution is uniquely determined by its smallest support point. This uniqueness holds even across different support cardinalities.

\paragraph{Combining compactness, analyticity, and uniqueness.}

The three preceding lemmas establish complementary properties of the stationary set $\mathcal{C}_L$: (i) Lemma~\ref{lem:stationary_analyticity} establishes that $\mathcal{C}_L$ is a real analytic subset of the open parameter domain $\Omega_L$;
(ii) Lemma~\ref{lem:stationary_compactness} establishes that $\mathcal{C}_L$ is compact; (iii)  Lemma~\ref{lem:stationary_extreme_uniqueness} establishes that the real analytic coordinate projection $f$ is injective on $\mathcal{C}_L$.
The following result from real analytic geometry allows us to combine these three properties. It states that a compact real analytic set cannot contain infinitely many points if its elements are uniquely identified by a real analytic scalar map. The proof is given in Appendix~\ref{app:analytic_finiteness}.

\begin{lemma}[Finiteness under an injective analytic map]
\label{lem:analytic_finiteness}
Let $\mathcal{C}$ be a compact real analytic subset of an open set $\Omega\subseteq\mathbb{R}^d$. If there exists a real analytic function $f:\Omega\to\mathbb{R}$ whose restriction to $\mathcal{C}$ is injective, then $\mathcal{C}$ is finite.
\end{lemma}

\begin{proof}[Proof of Theorem~\ref{thm:stationary_finiteness}]
Fix $1\leq L<K_\star$. By Lemmas~\ref{lem:stationary_compactness} and~\ref{lem:stationary_analyticity}, $\mathcal{C}_L$ is a compact real analytic subset of the open parameter domain $\Omega_L$. By Lemma~\ref{lem:stationary_extreme_uniqueness}, the real analytic coordinate projection $f:\Omega_L\to\mathbb{R}$, $f(\boldsymbol{\omega},\boldsymbol{m})=m_1$, is injective on $\mathcal{C}_L$. Therefore, all the assumptions of Lemma~\ref{lem:analytic_finiteness} are satisfied, and we conclude that $|\mathcal{C}_L|<\infty$.

By Proposition~\ref{prop:stationary_structure}, every stationary mixing distribution other than $P^\star$ has fewer than $K_\star$ support points. Thus, the total number of stationary mixing distributions is
\[
    1+\sum_{L=1}^{K_\star-1}|\mathcal{C}_L|<\infty.
\]
This completes the proof.
\end{proof}

\subsection{Proof of Lemma~\ref{lem:stationary_analyticity}:
Analyticity of the stationary equations}
\label{app:stationary_analyticity}

Recall $\Psi:\Omega_L\to\mathbb{R}^{2L}$ from \eqref{eq:stationary_analytic_map}, where
\begin{align}
    G_q(x) = \int_{\mathbb{R}}\phi(y-x) \frac{p^\star(y)}{q(y)}\,dy-1,
    \qquad \quad 
    G_q'(x) =\int_{\mathbb{R}}(y-x)\phi(y-x) \frac{p^\star(y)}{q(y)}\,dy.
    \label{eqn:Gq_recall}
\end{align}
Our aim is to establish that $G_q(m_\ell)$ and $G_q'(m_\ell)$ are jointly real analytic in $(\boldsymbol{\omega},\boldsymbol{m})\in\Omega_L$ for every $\ell\in[L]$.

For each fixed $y$, the integrands are analytic in the parameters wherever the denominator $q(y)$ does not vanish. To establish analyticity of the integrals, it suffices to establish nonvanishing of the denominator and uniform integrable domination in a complex neighborhood of each parameter vector.

Fix $\theta\in\Omega_L$. Writing
\[
    q(y)=\phi(y)\sum_{\ell=1}^{L} \omega_\ell e^{m_\ell y-m_\ell^2/2},
\]
the strict ordering of the support points ensures that, in a sufficiently small complex neighborhood of $\theta$, the first and last components uniformly dominate the left and right tails, respectively. On the remaining bounded interval, nonvanishing follows by continuity and positivity at $\theta$. Consequently, throughout this neighborhood,
\[
    |q(y)|\geq C\phi(y)e^{-c|y|},
    \qquad y\in\mathbb{R},
\]
for suitable constants $C,c>0$.
This bound guarantees nonvanishing of the denominator and uniform domination of the integrands by an integrable function of the form
\[
    C'(1+|y|)p^\star(y)e^{c'|y|}.
\]
By the standard theorem on integration of analytic functions under uniform integrable domination, $\Psi$ is jointly real analytic on $\Omega_L$. Hence, $\mathcal{C}_L=\Psi^{-1}(0)$ is a real analytic subset of $\Omega_L$.

\subsection{Proof of Lemma~\ref{lem:stationary_compactness}:
Compactness of stationary sets}
\label{app:stationary_compactness}

By Lemma~\ref{lem:interlacing}, all stationary support points lie between the extreme true means. Since the weights belong to the probability simplex, $\mathcal{C}_L$ is bounded in $\mathbb{R}^{2L}$. It therefore remains to establish that $\mathcal{C}_L$ is closed.

Consider a convergent sequence in $\mathcal{C}_L$, $(\boldsymbol{\omega}_k,\boldsymbol{m}_k) \to (\bar{\boldsymbol{\omega}},\bar{\boldsymbol{m}})$, and define
\[
    Q_k=\sum_{\ell=1}^{L}    \omega_{\ell,k}\delta_{m_{\ell,k}},
    \qquad
    \bar{Q}=\sum_{\ell=1}^{L}    \bar{\omega}_\ell\delta_{\bar{m}_\ell},
\]
with $q_k=\phi*Q_k$ and $\bar{q}=\phi*\bar{Q}$. Since nonnegativity and normalization of the weights are preserved under convergence, $\bar{Q}$ is a probability distribution with at most $L$ support points. Our objective is to show that $(\bar{\boldsymbol{\omega}},\bar{\boldsymbol{m}}) \in\mathcal{C}_L$.

\emph{(i) Stationarity of $\bar{Q}$.}
Set $B=\max_{j\in[K_\star]}|\mu_j^\star|$. By Lemma~\ref{lem:interlacing}, all true and fitted means lie in $[-B,B]$,
\[
    \frac{p^\star(y)}{q_k(y)} \leq e^{2B|y|+B^2/2}.
\]
This bound provides integrable domination for the integrands defining $G_{q_k}$~\eqref{eqn:Gq_recall} and its first two derivatives, uniformly for $x$ in compact intervals. Since $q_k\to\bar{q}$ pointwise, dominated convergence implies that, for any sequence $x_k\to\bar{x}$,
\[
    G_{q_k}^{(r)}(x_k) \to G_{\bar{q}}^{(r)}(\bar{x}),
    \qquad r=0,1,2.
\]
Passing to the limit in the stationary equations gives
\begin{align}
    G_{\bar{q}}(\bar{m}_\ell) = G_{\bar{q}}'(\bar{m}_\ell)=0,
    \qquad \ell\in[L].    \label{eq:compactness_limit_stationarity}
\end{align}
Hence, $\bar{Q}$ is stationary.

\emph{(ii) Preservation of the parameter domain.}
To establish that the limiting parameter vector belongs to $\mathcal{C}_L$, we must additionally show that it belongs to $\Omega_L$, namely, that the limiting support points remain distinct and all limiting weights remain strictly positive.

Since $\bar{Q}$ has at most $L<K_\star$ support points, $\bar{Q}\neq P^\star$. Therefore, by~\eqref{eq:mainpositive}, the zeros of $G_{\bar{q}}$ are precisely the support points of $\bar{Q}$, and $G_{\bar{q}}''(m)>0$, for $m\in\operatorname{supp}(\bar{Q})$. Together with~\eqref{eq:compactness_limit_stationarity}, this implies that
\[
    \bar{m}_\ell\in\operatorname{supp}(\bar{Q}),
    \qquad
    G_{\bar{q}}''(\bar{m}_\ell)>0,
    \qquad \ell\in[L].
\]

Suppose that two consecutive limiting support points coincide, namely, $\bar{m}_\ell=\bar{m}_{\ell+1}$. Since
\[
    G_{q_k}'(m_{\ell,k})
    =G_{q_k}'(m_{\ell+1,k})=0,
\]
Rolle's theorem guarantees the existence of $x_k\in(m_{\ell,k},m_{\ell+1,k})$ such that $G_{q_k}''(x_k)=0$. Since $x_k\to\bar{m}_\ell$, the convergence established in part (i) implies $G_{\bar{q}}''(\bar{m}_\ell)=0$, a contradiction. Hence, $\bar{m}_1<\cdots<\bar{m}_L$.

Moreover, since every $\bar{m}_\ell$ belongs to $\operatorname{supp}(\bar{Q})$ and the limiting support points are distinct, we necessarily have $\bar{\omega}_\ell>0$ for every $\ell\in[L]$. Consequently, $(\bar{\boldsymbol{\omega}},\bar{\boldsymbol{m}}) \in\Omega_L$.
Combining (i) and (ii), together with normalization of the limiting weights, yields $(\bar{\boldsymbol{\omega}},\bar{\boldsymbol{m}}) \in\mathcal{C}_L$, establishing closedness. Since $\mathcal{C}_L$ is closed and bounded in $\mathbb{R}^{2L}$, it is compact.

\subsection{Proof of
Lemma~\ref{lem:stationary_extreme_uniqueness}: Uniqueness given an extreme support point}
\label{app:stationary_extreme_uniqueness}

Suppose that $Q_1\neq Q_2$ and that their smallest support points coincide. Write $q_i=\phi*Q_i$ and $A_i=\operatorname{supp}(Q_i)$. Define
\[
    h(x):=G_{q_1}(x)-G_{q_2}(x) = \int_{\mathbb{R}}\phi(y-x) \frac{p^\star(y)(q_2(y)-q_1(y))} {q_1(y)q_2(y)}\,\mathrm{d}y.
\]
By injectivity of Gaussian convolution, $q_1\neq q_2$. Moreover, the function
\[
    r(y):=\frac{p^\star(y)}{q_1(y)} -\frac{p^\star(y)}{q_2(y)}
\]
is nonzero, continuous, and of at most exponential growth, by the bounds established in the proof of Lemma~\ref{lem:stationary_compactness}. The function $r$ has the same sign changes as $q_2-q_1$. Since $(q_2-q_1)/\phi$ is a nonzero exponential polynomial, Lemma~\ref{lem:descartes} guarantees that this number is finite. Therefore, Lemma~\ref{lem:variation} yields
\begin{align}
    N(h)\leq S(q_2-q_1).
    \label{eq:extreme_variation}
\end{align}

By stationarity and~\eqref{eq:mainpositive},
\begin{align}
    \begin{cases}
        h(x)<0, & x\in A_1\setminus A_2,\\
        h(x)>0, & x\in A_2\setminus A_1,\\
        h(x)=h'(x)=0, & x\in A_1\cap A_2.
    \end{cases}
    \label{eq:extreme_signs}
\end{align}

Let $c=|A_1\cap A_2|$, and let $s$ denote the number of sign changes of $h$ at the ordered noncommon support points, with $s=0$ if there are none. Each common support point contributes at least two zeros counted with multiplicity. Between consecutive noncommon support points with opposite signs, the total zero multiplicity must be odd, requiring at least one additional zero beyond the two already counted at each common support point. Therefore,
\begin{align}
    N(h)\geq 2c+s.
    \label{eq:extreme_zero_lower}
\end{align}

On the other hand, write
\[
    \frac{q_2(y)-q_1(y)}{\phi(y)} = \sum_{i=1}^{M}a_i e^{\lambda_i y},
    \qquad \lambda_1<\cdots<\lambda_M,
\]
where zero coefficients are omitted. By~\eqref{eq:extreme_signs}, the coefficients associated with noncommon support points have exactly $s$ sign changes. Inserting the coefficients associated with common support points introduces at most two additional sign changes per point, except for the smallest support point, which introduces at most one.

If its coefficient vanishes, it introduces no sign changes. If there are no noncommon support points, the coefficient sequence has at most $c$ terms and hence at most $c-1$ sign changes. In either case, since the smallest support point is common to both distributions, Lemma~\ref{lem:descartes} gives
\begin{align}
    S(q_2-q_1)\leq s+2c-1.
    \label{eq:extreme_zero_upper}
\end{align}

Combining~\eqref{eq:extreme_variation}, \eqref{eq:extreme_zero_lower}, and~\eqref{eq:extreme_zero_upper} yields
\[
    s+2c\leq N(h)\leq S(q_2-q_1)
    \leq s+2c-1,
\]
a contradiction. The result for the largest support point follows by reflection (of both mixing distributions and the true mixture).

\subsection{Proof of Lemma~\ref{lem:analytic_finiteness}:
Finiteness under an injective analytic map}
\label{app:analytic_finiteness}

By compactness and injectivity, $f$ is a homeomorphism onto its image. Moreover, $\mathcal{C}$ has finitely many connected components~\cite{bierstone1988semianalytic}. The image of each connected component is either a singleton or a nondegenerate closed interval. The latter is impossible by Sullivan's local Euler characteristic theorem~\cite{sullivan2006combinatorial}, since an endpoint of a closed interval has local Euler characteristic zero. Thus, every connected component is a singleton, and $\mathcal{C}$ is finite.

\clearpage
\section{Convergence to a stationary mixing distribution}
\label{app:stationary_convergence}

Classical convergence results for EM and other monotone iterative algorithms establish convergence to a single stationary point under appropriate compactness, continuity, and isolation conditions \citep{meyer1976,wu1983}. These conditions need not hold in the parameter space of Gaussian mixtures: individual fitted means may become unbounded as their weights vanish, and coincident components may give rise to continuous families of stationary parameter vectors.
We therefore study the EM dynamics directly in the space of mixing distributions. Building on Theorem~\ref{thm:stationary_finiteness}, we establish convergence of the entire sequence to a single stationary mixing distribution, without assuming bounded fitted means or isolated stationary parameter vectors. Let $W_p(P,Q)$ denote the Wasserstein distance of order $p$ between probability measures $P$ and $Q$ with finite $p$th absolute moments, and recall the definition of the EM update mixing distributions $Q_t$ from~\eqref{eq:em_mixing_distribution}. The following propostion is the main result of this section.

\begin{proposition}[Convergence to a stationary mixing distribution]
\label{prop:stationary_convergence}
For any $K\geq1$ and every initialization with positive mixture weights, the sequence of mixing distributions generated by population EM, $Q_t$, satisfies
\begin{align}
    \lim_{t\to\infty}W_p(Q_t,\bar{Q})=0,
    \qquad 1\leq p<\infty,
\end{align}
where $\bar{Q}$ is a stationary mixing distribution with at most $K$ support points. Moreover,
\begin{align}
    \lim_{t\to\infty}\mathcal{L}(\theta^{(t)}) =\mathbb{E}_{Y\sim p^\star}[\log\bar{q}(Y)],
    \qquad \bar{q}=\phi*\bar{Q}.
\end{align}
\end{proposition}

This result holds for arbitrary $K\geq1$, including underspecified models and initializations with coincident means. Our convergence analysis relies on Meyer's theorem, a classical result for monotone iterative algorithms used in the convergence analysis of EM and related algorithms \citep{meyer1976,wu1983,schifano2010}. For completeness, we state the special case relevant to our analysis (see also \citealp{lerman2018fast}).

\begin{theorem}[Meyer's convergence theorem {\citep{meyer1976}}]
\label{thm:meyer}
Let $(\mathcal{X},W_1)$ be a compact metric space, and let $M:\mathcal{X}\to\mathcal{X}$ and $V:\mathcal{X}\to\mathbb{R}$ be continuous mappings satisfying
\[
    V(M(Q))>V(Q)
    \qquad\text{whenever } M(Q)\neq Q.
\]
If $M$ has finitely many fixed points, then, for every $Q_0\in\mathcal{X}$, the sequence generated by $Q_{t+1}=M(Q_t)$ converges in $W_1$ to a fixed point $\bar{Q}$ of $M$.
\end{theorem}

To apply Theorem~\ref{thm:meyer}, we formulate the EM iteration as a mapping on the space of mixing distributions and take the population log-likelihood as the objective function $V$.
Recall the definition of the multiplicative weight-update factor $W_q$ from~\eqref{eq:weight-update-fun} and of the mean-update function $F_q$ from~\eqref{eq:mean-update-fun}. For a finitely supported mixing distribution $Q=\sum_{\ell=1}^L\omega_\ell\delta_{m_\ell}$ with $q=\phi*Q$, define the population EM operator on mixing distributions by
\begin{align}
    M_{\mathrm{mix}}(Q) =\sum_{\ell=1}^{L} \omega_\ell W_q(m_\ell)\delta_{F_q(m_\ell)}.
    \label{eq:em_mixing_operator}
\end{align}
By the EM update equations~\eqref{eq:F}, $Q_{t+1}=M_{\mathrm{mix}}(Q_t)$. The operator is independent of the component representation of $Q$, since components sharing the same mean have the same weight-update factor and the same updated mean.
We define the population log-likelihood functional
\begin{align}
    V(Q)=\mathbb{E}_{Y\sim p^\star}[\log(\phi*Q)(Y)].
\end{align}
To apply Theorem~\ref{thm:meyer} with $M=M_{\mathrm{mix}}$, we need to establish the following properties:
\begin{enumerate}[label=(\roman*),leftmargin=*]
    \item There exists a compact metric space $(\mathcal{X},W_1)$ containing the EM iterates for $t\geq1$ and satisfying $M_{\mathrm{mix}}(\mathcal{X})\subseteq\mathcal{X}$.

    \item Both $V$ and $M_{\mathrm{mix}}$ are continuous on $\mathcal{X}$ with respect to $W_1$.

    \item The population log-likelihood strictly increases under the EM update unless $Q$ is a fixed point of $M_{\mathrm{mix}}$.

    \item The operator $M_{\mathrm{mix}}$ has finitely many fixed points in $\mathcal{X}$.
\end{enumerate}
The first two properties follow from uniform moment bounds and the compactness and continuity lemmas stated below. The third follows from the EM ascent inequality, and the fourth from Theorem~\ref{thm:stationary_finiteness} once we establish that the fixed points are precisely the stationary mixing distributions.

We establish the four properties above and then apply Theorem~\ref{thm:meyer} to prove the proposition. In the following calculation, expectations involving $Y$ are with respect to $Y\sim p^\star$.

\paragraph{Moment bounds.} Let $Q^+=M_{\mathrm{mix}}(Q)$ and write $\omega_\ell^+=\omega_\ell W_q(m_\ell)$ and $m_\ell^+=F_q(m_\ell)$ for the updated weights and means. In this support representation, let $\gamma_\ell(y)=\omega_\ell\phi(y-m_\ell)/q(y)$.  By the EM update equations and Jensen's inequality applied to the probability density $\gamma_\ell(y)p^\star(y)/\mathbb{E}[\gamma_\ell(Y)]$, for every convex function $f$ with $\mathbb{E}[|f(Y)|]<\infty$, we have
\begin{align}
    \mathbb{E}_{X\sim Q^+}[f(X)]
    &=\sum_{\ell=1}^{L}\omega_\ell^+ f(m_\ell^+)
    \nonumber\\
    &=\sum_{\ell=1}^{L}\omega_\ell^+
    f\left(
        \frac{\mathbb{E}[Y\gamma_\ell(Y)]}
             {\mathbb{E}[\gamma_\ell(Y)]}
    \right)
    \nonumber\\
    &\leq\sum_{\ell=1}^{L}
    \frac{\omega_\ell^+}{\mathbb{E}[\gamma_\ell(Y)]}
    \mathbb{E}[\gamma_\ell(Y)f(Y)]
    \nonumber\\
    &=\mathbb{E}_{Y\sim p^\star}[f(Y)],
    \label{eq:convex_moment}
\end{align}
where the last equality follows from $\omega_\ell^+=\mathbb{E}[\gamma_\ell(Y)]$ and $\sum_{\ell=1}^{L}\gamma_\ell(Y)=1$. In particular, taking $f(x)=|x|^p$ gives
\begin{align}
    \sup_{t\geq1}\int_{\mathbb{R}}|x|^p\,\mathrm{d}Q_t(x)
    \leq\mathbb{E}_{Y\sim p^\star}[|Y|^p]<\infty,
    \qquad 1\leq p<\infty.
    \label{eq:mom}
\end{align}

We also use the standard characterization of Wasserstein convergence \citep[Theorem~6.9]{villani2009}: if $Q_k\Rightarrow Q$ and $\sup_k\int_{\mathbb{R}}|x|^{p+1}\,\mathrm{d}Q_k(x)<\infty$ for some $1\leq p<\infty$, then $W_p(Q_k,Q)\to 0$. 

\paragraph{Compactness of the mixing distribution space.} The second-moment bound allows us to work in a compact space of mixing distributions, as required by Theorem~\ref{thm:meyer}. The proof of the following lemma is given in Appendix~\ref{app:subsequence_convergence}.

\begin{lemma}[Compactness of the mixing distribution space]
\label{lem:subsequence_convergence}
For $B>0$, define
\begin{align}
    \mathcal{X}_{K,B}
    =\left\{Q\in\mathcal{P}(\mathbb{R}):
        |\operatorname{supp}(Q)|\leq K,\quad
        \int_{\mathbb{R}}x^2\,\mathrm{d}Q(x)\leq B\right\},
    \label{eq:compact_mixing_space}
\end{align}
where $\mathcal{P}(\mathbb{R})$ denotes the probability measures on $\mathbb{R}$. The space $\mathcal{X}_{K,B}$ is compact with respect to $W_1$.
\end{lemma}

The following lemma collects standard continuity properties of the likelihood and EM updates, which follow from dominated convergence and the characterization of Wasserstein convergence\citep[Theorem~6.9]{villani2009}. The proof is given in Appendix~\ref{app:em_continuity}.

\begin{lemma}[Continuity of the likelihood and EM updates]
\label{lem:em_limits}
Suppose that $Q_k\Rightarrow Q$ and
\[
    \sup_k\int_{\mathbb{R}}x^2\,\mathrm{d}Q_k(x)<\infty,
\]
where $Q_k$ and $Q$ are finitely supported mixing distributions. Write $q_k=\phi*Q_k$ and $q=\phi*Q$. Then the following statements hold:
\begin{enumerate}[label=(\roman*),leftmargin=*]
    \item The population log-likelihood is continuous, $\mathbb{E}_{Y\sim p^\star}[\log q_k(Y)]\to\mathbb{E}_{Y\sim p^\star}[\log q(Y)]$.

    \item The update functions are continuous: for every compact interval $I\subset\mathbb{R}$, $W_{q_k}\to W_q$, and $F_{q_k}\to F_q$ in $C^1(I)$.

    \item The EM operator is continuous,  $W_1(M_{\mathrm{mix}}(Q_k),M_{\mathrm{mix}}(Q)) \to 0$.
\end{enumerate}
\end{lemma}

\subsection{Proof of Proposition~\ref{prop:stationary_convergence}}
\label{app:proof_stationary_convergence}

Set $B=\mathbb{E}_{Y\sim p^\star}[Y^2]$. By Lemma~\ref{lem:subsequence_convergence}, $\mathcal{X}_{K,B}$ is compact with respect to $W_1$. Since an EM update cannot increase the number of support points, \eqref{eq:convex_moment} with $f(x)=x^2$ implies that $M_{\mathrm{mix}}$ maps $\mathcal{X}_{K,B}$ into itself and $Q_t\in\mathcal{X}_{K,B}$ for every $t\geq1$. By Lemma~\ref{lem:em_limits}, $V$ and $M_{\mathrm{mix}}$ are continuous on $\mathcal{X}_{K,B}$ with respect to $W_1$.

For the support representation~\eqref{eq:support_representation} of $Q$, write $\omega_\ell^+=\omega_\ell W_q(m_\ell)$ and $m_\ell^+=F_q(m_\ell)$. The standard EM ascent inequality gives
\begin{align}
    V(M_{\mathrm{mix}}(Q))-V(Q)
    &\geq D_{\mathrm{KL}}(\boldsymbol{\omega}^+\|\boldsymbol{\omega}) +\frac{1}{2}\sum_{\ell=1}^{L} \omega_\ell^+(m_\ell^+-m_\ell)^2.
    \label{eq:ascent}
\end{align}
Since all updated weights are positive, equality of the likelihood values implies $\omega_\ell^+=\omega_\ell$ and $m_\ell^+=m_\ell$ for all $\ell\in[L]$, or, equivalently, $G_q(m_\ell)=G_q'(m_\ell)=0$ by~\eqref{eq:weight-update-fun} and~\eqref{eq:weight_mean_identity}. Conversely, these stationarity conditions leave every support point and weight unchanged. Therefore,
\begin{align}
    V(M_{\mathrm{mix}}(Q))=V(Q)
    \quad\Longleftrightarrow\quad
    M_{\mathrm{mix}}(Q)=Q
    \quad\Longleftrightarrow\quad
    Q\text{ is stationary}.
\end{align}
By Theorem~\ref{thm:stationary_finiteness}, the set of stationary mixing distributions is finite. Thus, all assumptions of Theorem~\ref{thm:meyer} are satisfied with $\mathcal{X}=\mathcal{X}_{K,B}$ and $M=M_{\mathrm{mix}}$. Applying the theorem starting from $Q_1$ yields $W_1(Q_t,\bar{Q})\to 0$ for some stationary mixing distribution $\bar{Q}\in\mathcal{X}_{K,B}$.

We use the standard characterization of Wasserstein convergence \citep[Definition~6.8 and Theorem~6.9]{villani2009}: convergence in $W_p$ is equivalent to weak convergence together with convergence of the $p$th absolute moments. In particular, if $Q_k\Rightarrow Q$ and $\sup_k\int_{\mathbb{R}}|x|^{p+1}\,\mathrm{d}Q_k(x)<\infty$, then $W_p(Q_k,Q)\to 0$. By~\eqref{eq:mom} and the characterization of Wasserstein convergence, $W_p(Q_t,\bar{Q})\to 0$ for every $1\leq p<\infty$.
Finally, Lemma~\ref{lem:em_limits}(i) gives $\lim_{t\to\infty}\mathcal{L}(\theta^{(t)}) =\mathbb{E}_{Y\sim p^\star}[\log\bar{q}(Y)]$ for $ \bar{q}=\phi*\bar{Q}$.

\subsection{Proof of Lemma~\ref{lem:subsequence_convergence}:
Compactness of the mixing distribution space}
\label{app:subsequence_convergence}

Consider a sequence $(Q_k)$ in $\mathcal{X}_{K,B}$. Write $Q_k=\sum_{j=1}^K\pi_{j,k}\delta_{\mu_{j,k}}$, allowing zero weights. By compactness of the probability simplex, we may extract a subsequence along which all weights converge to $\bar{\pi}_j$. The second-moment bound implies that $\mu_{j,k}$ is bounded whenever $\bar{\pi}_j>0$. Passing to a further subsequence, these means converge to finite limits $\bar{\mu}_j$. Along this subsequence,
\[
    Q_k\Rightarrow\bar{Q} := \sum_{j:\,\bar{\pi}_j>0}\bar{\pi}_j\delta_{\bar{\mu}_j},
\]
by convergence against bounded continuous functions. Moreover,
\begin{align}
    \int_{\mathbb{R}}x^2\,\mathrm{d}\bar{Q}(x) = \sum_{j:\,\bar{\pi}_j>0}\bar{\pi}_j\bar{\mu}_j^2
    \leq B,
\end{align}
so $\bar{Q}\in\mathcal{X}_{K,B}$. The uniform second-moment bound and the characterization of Wasserstein convergence \citep[Theorem~6.9]{villani2009} imply convergence of the subsequence in $W_1$. Hence, $\mathcal{X}_{K,B}$ is compact in $W_1$.

\subsection{Proof of Lemma~\ref{lem:em_limits}:
Continuity of the likelihood and EM updates}
\label{app:em_continuity}

\begin{proof}
\emph{(i) Continuity of the population log-likelihood.}\ Set $C_0=(\sup_k\int x^2\,\mathrm{d}Q_k(x))^{1/2}$. By Jensen's inequality and the Cauchy-Schwarz inequality,
\begin{align}
    q_k(y)
    &=\phi(y)\int_{\mathbb{R}}e^{yx-x^2/2}\,\mathrm{d}Q_k(x) \geq \phi(y)e^{-C_0|y|-C_0^2/2}.
    \label{eq:lower}
\end{align}
Since $q_k(y)\to q(y)>0$ pointwise and $q_k(y)\leq\phi(0)$, dominated convergence gives $\mathbb{E}_{Y\sim p^\star}[\log q_k(Y)]\to\mathbb{E}_{Y\sim p^\star}[\log q(Y)]$.

\emph{(ii) Continuity of the update functions.}\ By~\eqref{eq:lower} and the Gaussian form of $p^\star$, the ratio $p^\star/q_k$ grows at most exponentially in $|y|$, uniformly in $k$. On any compact interval $I$, the Gaussian kernel and its first two derivatives in $x$ are uniformly bounded by a polynomial in $|y|$ times a Gaussian with an exponential factor. Differentiating~\eqref{eq:weight-update-fun} under the integral and applying dominated convergence to the supremum over $x\in I$ of the absolute integrand differences gives $W_{q_k}\to W_q$ in $C^2(I)$. By~\eqref{eq:weight_mean_identity},
\begin{align}
    F_q(x)=x+\frac{W_q'(x)}{W_q(x)}.
\end{align}
Since $W_q$ is strictly positive on $I$, it follows that $F_{q_k}\to F_q$ in $C^1(I)$.

\emph{(iii) Continuity of the EM operator.}\ For every bounded continuous function $f$, the definition of $M_{\mathrm{mix}}$ and~\eqref{eq:weight-update-fun} give
\begin{align}
    \int_{\mathbb{R}}f\,\mathrm{d}M_{\mathrm{mix}}(Q_k) = \int_{\mathbb{R}}p^\star(y) \frac{\int_{\mathbb{R}}f(F_{q_k}(x))\phi(y-x)\,\mathrm{d}Q_k(x)}{q_k(y)} \,\mathrm{d}y.
\end{align}
For each fixed $y$, local uniform convergence of $F_{q_k}$, boundedness and continuity of $f$, and decay of the Gaussian kernel imply that $f(F_{q_k}(x))\phi(y-x)$ converges uniformly in $x\in\mathbb{R}$ to $f(F_q(x))\phi(y-x)$. By convergence of $Q_k$, the numerator therefore converges to the corresponding integral with respect to $Q$. Since $q_k(y)\to q(y)>0$ and
\begin{align}
    \left|\frac{\int_{\mathbb{R}}f(F_{q_k}(x))\phi(y-x)\,\mathrm{d}Q_k(x)}{q_k(y)}
    \right|\leq\|f\|_\infty,
\end{align}
dominated convergence gives
\begin{align}
    \int_{\mathbb{R}}f\,\mathrm{d}M_{\mathrm{mix}}(Q_k) \to \int_{\mathbb{R}}f\,\mathrm{d}M_{\mathrm{mix}}(Q).
\end{align}
Hence, $M_{\mathrm{mix}}(Q_k)\Rightarrow M_{\mathrm{mix}}(Q)$. Moreover, by~\eqref{eq:convex_moment},
\begin{align}
    \sup_k\int_{\mathbb{R}}x^2\,\mathrm{d}M_{\mathrm{mix}}(Q_k)(x)\leq \mathbb{E}_{Y\sim p^\star}[Y^2]<\infty.
\end{align}
By the characterization of Wasserstein convergence \citep[Theorem~6.9]{villani2009},
$W_1(M_{\mathrm{mix}}(Q_k),M_{\mathrm{mix}}(Q))\to 0$.
\end{proof}

\clearpage
\section{Proof of Theorem~\ref{thm:global}:
Global convergence of population EM}
\label{app:global}

\subsection{Proof of Theorem~\ref{thm:global}}
By Proposition~\ref{prop:stationary_convergence}, the sequence of mixing distributions converges to a single stationary mixing distribution $\bar{Q}$ for arbitrary $K\geq1$. It remains to establish that $\bar{Q}=P^\star$, assuming $K\geq K_\star$, the initial weights are positive, and the initial fitted means are pairwise distinct.

\paragraph{Convergence of individual fitted means.} Convergence of the mixing distributions does not directly imply convergence of the individual fitted means, particularly for components whose weights vanish asymptotically. The following proposition establishes that for a suboptimal stationary limit, every fitted mean converges either to a support point of the limiting mixing distribution or to $+\infty$ or $-\infty$. Moreover, initially distinct fitted means cannot converge to the same finite point.

\begin{proposition}
[Convergence of fitted means under a suboptimal limit]
\label{prop:mean_convergence}
Suppose that $Q_t\Rightarrow\bar{Q}\neq P^\star$, where $\bar{Q}$ is a stationary mixing distribution with support $\operatorname{supp}(\bar{Q})=\{m_1,\ldots,m_L\}$, where $m_1<\cdots<m_L$. Then the following statements hold:
\begin{enumerate}[label=(\roman*),leftmargin=*]
    \item \emph{(Convergence of fitted means.)} For every $j\in[K]$, the limit $\bar{\mu}_j:=\lim_{t\to\infty}\mu_j^{(t)}$ exists in the extended real line $\overline{\mathbb{R}}:=\mathbb{R}\cup\{-\infty,+\infty\}$.

    \item \emph{(Characterization of finite limits.)} For every $j\in[K]$,
    \begin{align}
        \bar{\mu}_j\in\mathbb{R}
        \quad\Longrightarrow\quad
        \bar{\mu}_j\in\operatorname{supp}(\bar{Q}).
    \end{align}

    \item \emph{(Distinctness of finite limits.)} For every $i,j\in[K]$ with $\mu_i^{(0)}\neq\mu_j^{(0)}$,
    \begin{align}
        \bar{\mu}_i,\bar{\mu}_j\in\mathbb{R}
        \quad\Longrightarrow\quad
        \bar{\mu}_i\neq\bar{\mu}_j.
    \end{align}
\end{enumerate}
\end{proposition}

The proof is given in Appendix~\ref{app:mean_convergence}.

\paragraph{Exclusion of infinite limiting means.} The remaining possibility is that some fitted means diverge to infinity. We exclude this possibility by showing that at least one diverging component would experience sustained weight growth, contradicting the boundedness of the mixture weights. The proof is given in Appendix~\ref{app:tail_growth}.

\begin{proposition}
[Exclusion of diverging fitted means]
\label{prop:tail_growth}
Suppose that $Q_t\Rightarrow\bar{Q}\neq P^\star$, where $\bar{Q}$ is a stationary mixing distribution. Then, for every $j\in[K]$, $\bar{\mu}_j:=\lim_{t\to\infty}\mu_j^{(t)}\in\mathbb{R}$. Consequently, by Proposition~\ref{prop:mean_convergence}, $\bar{\mu}_j\in\operatorname{supp}(\bar{Q})$, for every $j\in[K]$.
\end{proposition}

\begin{proof}[Proof of Theorem~\ref{thm:global}]
By Proposition~\ref{prop:stationary_convergence}, the sequence of mixing distributions converges  to a stationary mixing distribution $\bar{Q}$. Suppose, toward a contradiction, that $\bar{Q}\neq P^\star$, and write $L=|\operatorname{supp}(\bar{Q})|$. By Proposition~\ref{prop:stationary_structure}, $L<K_\star$.
By Propositions~\ref{prop:mean_convergence} and~\ref{prop:tail_growth}, every fitted mean converges to a point in $\operatorname{supp}(\bar{Q})$. Moreover, since the initial fitted means are pairwise distinct, their limits are pairwise distinct. Consequently,
\begin{align}
    K =|\{\bar{\mu}_1,\ldots,\bar{\mu}_K\}| \leq|\operatorname{supp}(\bar{Q})| = L<K_\star\leq K,
\end{align}
a contradiction.

Therefore, $\bar{Q}=P^\star$ and, by Proposition~\ref{prop:stationary_convergence}, $W_p(Q_t,P^\star)\to 0$ for $1\leq p<\infty$, and in particular, $Q_t\Rightarrow P^\star$. Moreover, $\lim_{t\to\infty}\mathcal{L}(\theta^{(t)}) =\mathcal{L}_\star$, or, equivalently,
\begin{align}
    \lim_{t\to\infty} D_{\mathrm{KL}}(p^\star\|q_t)=0.
\end{align}
\end{proof}

\subsection{Proof of Proposition~\ref{prop:mean_convergence}}
\label{app:mean_convergence}

Write $\bar{q}=\phi*\bar{Q}$. By~\eqref{eq:mom} and Lemma~\ref{lem:em_limits}, $W_{q_t}\to W_{\bar{q}}$ and $F_{q_t}\to F_{\bar{q}}$ in $C^1$ on every compact interval. We prove the three claims in turn. 

\emph{(i) Existence of the limits.}\ For a fixed component $j$, suppose, towards contradiction, that
\begin{align}
    a:=\liminf_{t\to\infty}\mu_j^{(t)}<\limsup_{t\to\infty}\mu_j^{(t)}=:b.
\end{align}
By~\eqref{eq:weight_mean_identity},
\begin{align}
    F_{\bar{q}}(x)-x=\frac{G_{\bar{q}}'(x)}{1+G_{\bar{q}}(x)}.
\end{align}
where $G_q$ is defined in~\eqref{eq:G}. Since $p^\star/\bar{q}$ grows at most exponentially, $G_{\bar{q}}$ is real analytic on $\mathbb{R}$ by
the analyticity of Gaussian convolution. Moreover, $G_{\bar{q}}$ is nonconstant by~\eqref{eq:mainpositive} and stationarity. Hence $G_{\bar{q}}'$ cannot vanish identically on any open interval, and there exists a finite $c\in(a,b)$ such that $F_{\bar{q}}(c)\neq c$.

If $F_{\bar{q}}(c)>c$, then $F_{q_t}(c)>c$ for all sufficiently large $t$. By strict monotonicity of $F_{q_t}$ (Lemma~\ref{lem:em_order}),
\begin{align}
    \mu_j^{(t)}\geq c
    \quad\Longrightarrow\quad
    \mu_j^{(t+1)}=F_{q_t}(\mu_j^{(t)})\geq F_{q_t}(c)>c.
\end{align}
Since $b>c$, the mean enters $[c,\infty)$ at some sufficiently large iteration and cannot subsequently leave, contradicting $a<c$. If $F_{\bar{q}}(c)<c$, the same argument with $(-\infty,c]$ gives a contradiction to $b>c$. Hence $a=b$, establishing convergence in the extended real line.

\emph{(ii) Finite limits belong to the support.}\  Suppose $\mu_j^{(t)}\to x\in\mathbb{R}$ with $x\notin\operatorname{supp}(\bar{Q})$. By~\eqref{eq:mainpositive} and local uniform convergence,
\[
    W_{q_t}(\mu_j^{(t)})\longrightarrow W_{\bar{q}}(x)=1+G_{\bar{q}}(x)>1.
\]
Consequently, for some $\eta>0$ and all sufficiently large $t$,$\pi_j^{(t+1)}\geq(1+\eta)\pi_j^{(t)}$. Since the weights remain positive, this contradicts their boundedness. Thus every finite limiting mean belongs to the support of $\bar{Q}$, regardless of whether its weight vanishes asymptotically.

\emph{(iii) Distinct fitted means cannot merge.}\  Suppose two initially distinct means converge to the same finite point $m$. By (ii), $m\in\operatorname{supp}(\bar{Q})$. The identity~\eqref{eq:weight_mean_identity} and the stationarity conditions give
\begin{align}
    F_{\bar{q}}(m)=m,\qquad    F_{\bar{q}}'(m)=1+G_{\bar{q}}''(m)>1,
\end{align}
where the strict inequality follows from~\eqref{eq:mainpositive}. By continuity of $F_{\bar{q}}'$ and local $C^1$ convergence of the mean-update functions, there are $\delta,c>0$ such that $F_{q_t}'(x)\geq1+c$ for all $x\in[m-\delta,m+\delta]$ and all sufficiently large $t$. The two means eventually lie in this interval, so the mean value theorem yields
\[
    |\mu_i^{(t+1)}-\mu_j^{(t+1)}|
    \geq(1+c)|\mu_i^{(t)}-\mu_j^{(t)}|.
\]
By Lemma~\ref{lem:em_order}, initially distinct means remain distinct at every finite iteration. Their distance therefore cannot converge to zero, a contradiction.

\subsection{Proof of Proposition~\ref{prop:tail_growth}}
\label{app:tail_growth}

By Proposition~\ref{prop:mean_convergence}, every fitted mean converges in the extended real line. By symmetry, it suffices to exclude convergence to $+\infty$. Suppose, toward contradiction, that some fitted means converge to $+\infty$. By order preservation, let $x_t=\mu_{j_+}^{(t)}$ be the smallest such mean. By Lemma~\ref{lem:interlacing}, we may choose $b$ satisfying
\begin{align}
    \max\operatorname{supp}(\bar{Q})<b<\mu_+^\star,
    \qquad    \mu_+^\star=\max_{j\in[K_\star]}\mu_j^\star.
\end{align}
By Proposition~\ref{prop:mean_convergence}, for all sufficiently large $t$, every fitted mean is either at most $b$ or at least $x_t$.

By the convex-moment bound~\eqref{eq:convex_moment} and Markov's inequality, for every $\lambda>0$,
\[
    Q_t([x_t,\infty))
    \leq e^{-\lambda x_t}\mathbb{E}_{Y\sim p^\star}[e^{\lambda Y}]
    \leq e^{-\lambda(x_t-\mu_+^\star)+\lambda^2/2}.
\]
Taking $\lambda=x_t-\mu_+^\star$ gives
\begin{align}\label{eq:gaussian_tail_mixing}
    Q_t([x_t,\infty))
    \leq e^{-(x_t-\mu_+^\star)^2/2}.
\end{align}

We now use~\eqref{eq:gaussian_tail_mixing} to compare the fitted and true densities near the diverging mean $x_t$. Fix $u>0$. Since, for all sufficiently large $t$, every fitted mean is either at most $b$ or at least $x_t$, we decompose the fitted density as
\begin{align}
    q_t(x_t-u) =\int_{(-\infty,b]} \phi(x_t-u-z)\,\mathrm{d}Q_t(z) + \int_{[x_t,\infty)} \phi(x_t-u-z)\,\mathrm{d}Q_t(z). \label{eq:tail_density_decomposition}
\end{align}
For the first integral, since $x_t-u-b>0$ for sufficiently large $t$ and $\phi$ is decreasing on the positive real line,
\begin{align}
    \int_{(-\infty,b]} \phi(x_t-u-z)\,\mathrm{d}Q_t(z) \leq\phi(x_t-u-b)Q_t((-\infty,b]) \leq\phi(x_t-u-b).
    \label{eq:tail_density_left}
\end{align}
For the second integral, using $\phi(z)\leq\phi(0)$ and the tail bound~\eqref{eq:gaussian_tail_mixing}, we obtain
\begin{align}
    \int_{[x_t,\infty)}
    \phi(x_t-u-z)\,\mathrm{d}Q_t(z)
    &\leq\phi(0)Q_t([x_t,\infty))
    \nonumber\\
    &\leq\phi(0)e^{-(x_t-\mu_+^\star)^2/2}
    \nonumber\\
    &=\phi(x_t-\mu_+^\star).
    \label{eq:tail_density_right}
\end{align}
Substituting~\eqref{eq:tail_density_left} and~\eqref{eq:tail_density_right} into~\eqref{eq:tail_density_decomposition} gives
\begin{align}
    q_t(x_t-u) \leq\phi(x_t-u-b)+\phi(x_t-\mu_+^\star).
    \label{eq:tail_density_upper}
\end{align}
On the other hand, retaining only the contribution of the rightmost true component gives
\begin{align}
    p^\star(x_t-u) \geq\pi_+^\star\phi(x_t-u-\mu_+^\star),
    \label{eq:tail_density_lower}
\end{align}
where $\pi_+^\star$ is the true weight associated with $\mu_+^\star$.
Combining~\eqref{eq:tail_density_upper} and~\eqref{eq:tail_density_lower}, we obtain
\begin{align}
    \frac{q_t(x_t-u)}{p^\star(x_t-u)}
    &\leq\frac{1}{\pi_+^\star}
    \left(
        \frac{\phi(x_t-u-b)}
             {\phi(x_t-u-\mu_+^\star)}
        +\frac{\phi(x_t-\mu_+^\star)}
             {\phi(x_t-u-\mu_+^\star)}
    \right)
    \nonumber\\
    &=\frac{1}{\pi_+^\star}
    \left(
        \frac{\phi(z_t+\epsilon_0)}{\phi(z_t)}
        +\frac{\phi(z_t+u)}{\phi(z_t)}
    \right)
    \nonumber\\
    &=\frac{1}{\pi_+^\star}
    \left(
        e^{-\epsilon_0 z_t-\epsilon_0^2/2}
        +e^{-uz_t-u^2/2}
    \right),
    \label{eq:tail_density_ratio}
\end{align}
where $z_t=x_t-u-\mu_+^\star$ and $\epsilon_0=\mu_+^\star-b$. Since $z_t\to+\infty$, $\epsilon_0>0$, and $u>0$, both terms on the right-hand side of~\eqref{eq:tail_density_ratio} converge to zero. Therefore,
\begin{align}
    \lim_{t\to\infty}
    \frac{q_t(x_t-u)}{p^\star(x_t-u)}=0,
    \qquad \text{for every } u>0.
    \label{eq:tail_density_ratio_limit}
\end{align}
This density ratio limit implies that the EM weight-update factor associated with the diverging mean grows without bound, that is, by Fatou's lemma,
\begin{align}\label{eq:tail_growth}
    W_{q_t}(x_t) \geq\int_0^\infty \phi(u)\frac{p^\star(x_t-u)}{q_t(x_t-u)}\,\mathrm{d}u \longrightarrow\infty.
\end{align}
Thus, by the EM weight-update rule~\eqref{eq:F},
\begin{align}
    \pi_{j_+}^{(t+1)} = \pi_{j_+}^{(t)}W_{q_t}(x_t) \geq 2\pi_{j_+}^{(t)}
\end{align}
for all sufficiently large $t$, contradicting positivity and boundedness of the mixture weights.
Reflection excludes convergence to $-\infty$, completing the proof.

\clearpage
\section{Proof of Proposition~\ref{prop:weak_instability}: exponentially weak instability}
\label{app:slow}

To characterize the stationary point and its instability, we introduce a parameterization of the full five-dimensional parameter space by
\begin{align}
    \boldsymbol{\mu}
    &=(\mu_{\mathrm{L}}+(1-\alpha)h, \mu_{\mathrm{L}}-\alpha h,\mu_{\mathrm{R}}),\\
    \boldsymbol{\pi}
    &=(\alpha w_{\mathrm{L}}, (1-\alpha)w_{\mathrm{L}},1-w_{\mathrm{L}}),
\end{align}
where $h$ determines the separation between the two left means, and $\alpha\in(0,1)$ determines the division of their aggregate weight. The stationary point of interest corresponds to $h=0$ and $\alpha=1/2$.

Our proof proceeds in three steps. First, fixing $h=0$ and $\alpha=1/2$, we consider the reduced likelihood as a function of the three parameters $(\mu_{\mathrm{L}},\mu_{\mathrm{R}},w_{\mathrm{L}})$,
\begin{align}
    \label{eqn:reduced_likelhood}
    \mathcal{L}_{\mathrm{red}} = \mathbb{E}_{Y \sim p^\star} \big[\log\left( w_{\mathrm{L}}\phi(Y-\mu_{\mathrm{L}}) +(1-w_{\mathrm{L}})\phi(Y-\mu_{\mathrm{R}}) \right)\big].
\end{align}
Differentiating the reduced log-likelihood with respect to $(\mu_{\mathrm{L}},\mu_{\mathrm{R}},w_{\mathrm{L}})$ gives
\begin{align} \label{eqn:gradient_formula}
    \nabla\mathcal{L}_{\mathrm{red}} = \mathbb{E}_{Y \sim p^\star}
    \begin{pmatrix}
        \tau(Y)(Y-\mu_{\mathrm{L}})\\
        (1-\tau(Y))(Y-\mu_{\mathrm{R}})\\
        \dfrac{\tau(Y)}{w_{\mathrm{L}}} -\dfrac{1-\tau(Y)}{1-w_{\mathrm{L}}}
    \end{pmatrix}.
\end{align}
where the aggregated responsibility $\tau(Y)$ is defined in~\eqref{eq:tau}. We establish the existence of a local maximum of~\eqref{eqn:reduced_likelhood} near $(-R,0,1/3)$ and show that its Hessian is negative definite (Lemmas~\ref{lem:reduced_stationary} and~\ref{lem:reduced_hessian}).

Second, we consider the two remaining directions, associated with $h$ and $\alpha$, and establish that the constructed point is stationary with respect to the full five-dimensional parameter space. We further show that the mixed second derivatives involving these two parameters vanish, while the curvature along $h$ is strictly positive and the likelihood is constant along $\alpha$ when $h=0$. Consequently, the full Hessian has exactly three negative eigenvalues, one positive eigenvalue, and one zero eigenvalue, establishing that the constructed stationary point is a strict saddle (Lemma~\ref{lem:full_hessian}).

Finally, we relate the curvature of the log-likelihood to the eigenvalues of the population EM Jacobian, establishing that there is exactly one unstable eigenvalue and that its gap from one decays exponentially as $R\to\infty$ (Lemmas~\ref{lem:unstable_eigenvalue} and~\ref{lem:asymptotic_gap}).

\subsection{Construction of the stationary point}
Recall that an observation $Y$ from the mixture \eqref{eq:motivating_example} is generated according to $Y=X+Z$, where $X$ is drawn uniformly from $\{-R,-a,a\}$ and $Z\sim\mathcal{N}(0,1)$ is independent of $X$. We are interested in the regime $R\to\infty$, in which the isolated component becomes increasingly separated from the other two components. In a neighborhood of the configuration $(\mu_{\mathrm{L}},\mu_{\mathrm{R}},w_{\mathrm{L}}) =(-R,0,1/3)$, we therefore expect that $\tau(Y)$, as defined in~\eqref{eq:tau}, to approach one when $X=-R$ and zero when $X=\pm a$. We define the assignment error as
\begin{align} \label{eqn:varepsilon_def}
    \varepsilon=\tau(Y)-\mathbf{1}_{\{X=-R\}}.
\end{align}
The following lemma establishes that this error decays exponentially in $R^2$.

\begin{lemma}[Exponential decay of the assignment error]
\label{lem:assignment_error}
Let $U$ be a closed ball of sufficiently small fixed radius centered at $(-R,0,1/3)$ in the parameter space $(\mu_{\mathrm{L}},\mu_{\mathrm{R}},w_{\mathrm{L}})$. For fixed $a>0$, there exist constants $C,c>0$, independent of $R$, such that, for all sufficiently large $R$,
\begin{align}\label{eq:overlapbound}
    \mathbb{E}\left[\sup_U|\varepsilon|\right]
    \leq Ce^{-cR^2}.
\end{align}
\end{lemma}

\begin{proof}
Using the definition of the Gaussian density $\phi$, \eqref{eq:tau} can be written as
\begin{align}
    \tau(y) &=\left( 1+\frac{1-w_{\mathrm{L}}}{w_{\mathrm{L}}} \frac{\phi(y-\mu_{\mathrm{R}})} {\phi(y-\mu_{\mathrm{L}})} \right)^{-1}\nonumber\\
    &=\left(1+\frac{1-w_{\mathrm{L}}}{w_{\mathrm{L}}} \exp\left( \frac{(y-\mu_{\mathrm{L}})^2 -(y-\mu_{\mathrm{R}})^2}{2} \right) \right)^{-1}\nonumber\\
    &=\left(
        1+\exp\left[(\mu_{\mathrm{R}}-\mu_{\mathrm{L}}) \left(y-\frac{\mu_{\mathrm{L}}+\mu_{\mathrm{R}}}{2}\right) + \log \frac{1-w_{\mathrm{L}}}{w_{\mathrm{L}}} \right] \right)^{-1}\nonumber\\
        &=\frac{1}{1+e^{D(y-b)}},
    \label{eq:logistic}
\end{align}
where
\begin{align}
    D=\mu_{\mathrm{R}}-\mu_{\mathrm{L}},\qquad b=\frac{\mu_{\mathrm{L}}+\mu_{\mathrm{R}}}{2} + \frac{1}{D}\log\frac{w_{\mathrm{L}}}{1-w_{\mathrm{L}}}.
\end{align}
Here, $D$ is the separation between the two fitted means, and $b$ is the point at which the two components have equal responsibilities, namely, $\tau(b)=1/2$.

Uniformly on $U$, we have $D=R+O(1)$ and $b=-R/2+O(1)$. Since $Y=X+Z$, on the event $|Z|\leq R/8$ we have
\begin{align}
    \begin{cases}
        D(Y-b)\leq -cR^2, & X=-R,\\
        D(Y-b)\geq cR^2, & X=\pm a,
    \end{cases}
\end{align}
for some $c>0$ and all sufficiently large $R$, uniformly on $U$. Consequently, by \eqref{eq:logistic}, $\sup_U|\varepsilon|\leq e^{-cR^2}$ on $\{|Z|\leq R/8\}$. On the complementary event, $\sup_U|\varepsilon|\leq1$. Therefore,
\begin{align}
    \mathbb{E}\left[\sup_U|\varepsilon|\right]
    &\leq e^{-cR^2}+\mathbb{P}(|Z|>R/8)\nonumber\\
    &\leq e^{-cR^2}+2e^{-R^2/128},
\end{align}
which establishes \eqref{eq:overlapbound}.
\end{proof}

Since $|\varepsilon|\leq1$, the bound \eqref{eq:overlapbound} also holds for any fixed power $|\varepsilon|^p$, $p\geq1$. Moreover, by the Cauchy-Schwarz inequality, multiplying these powers by any fixed polynomial in $R$ and $|Z|$ preserves exponential decay in expectation. The same conclusions hold for $\tau(Y)(1-\tau(Y))$, since $\tau(Y)(1-\tau(Y))\leq|\varepsilon|$.

\begin{lemma}[Existence of a reduced stationary point]
\label{lem:reduced_stationary}
For all sufficiently large $R$, the stationarity equations \eqref{eq:reduced_stationarity} admit a solution satisfying
\begin{align}\label{eq:betaR}
    (\mu_{\mathrm{L}}+R,\mu_{\mathrm{R}},w_{\mathrm{L}}) = (0,0,1/3)+O(e^{-cR^2}),
\end{align}
for some constant $c>0$.
\end{lemma}

\begin{proof}
Recall that $\tau(Y)=\mathbf{1}_{\{X=-R\}}+\varepsilon$. Since
\begin{align}
    \mathbb{E}_{Y \sim p^\star}[\mathbf{1}_{\{X=-R\}}]&=1/3,\\
    \mathbb{E}_{Y \sim p^\star}[Y\mathbf{1}_{\{X=-R\}}]&=-R/3,\\
    \mathbb{E}_{Y \sim p^\star}[Y\mathbf{1}_{\{X\neq-R\}}]&=0,
\end{align}
the stationarity equations \eqref{eq:reduced_stationarity} can be written using~\eqref{eqn:varepsilon_def} as
\begin{align}
    -\frac{\mu_{\mathrm{L}}+R}{3} + \mathbb{E}[\varepsilon(Y-\mu_{\mathrm{L}})]&=0,\\
    -\frac{2}{3}\mu_{\mathrm{R}} - \mathbb{E}[\varepsilon(Y-\mu_{\mathrm{R}})]&=0,\\ \frac{1}{3}+\mathbb{E}[\varepsilon]-w_{\mathrm{L}}&=0.
\end{align}
Let $U$ be the ball in Lemma~\ref{lem:assignment_error}. By that lemma and the Cauchy-Schwarz inequality, all three assignment error terms are $O(e^{-cR^2})$ uniformly on $U$, possibly with a smaller constant $c>0$. Consequently, any solution in $U$ satisfies \eqref{eq:betaR}.

To establish existence, we show that the reduced log-likelihood $\mathcal{L}_{\mathrm{red}}$ admits a local maximum in the interior of $U$. Such a point necessarily satisfies the stationarity conditions \eqref{eq:reduced_stationarity} and, upon duplicating its left component, yields a stationary point of the full three-component log-likelihood.

Our strategy is to show that at every boundary point of $U$, moving toward its center strictly increases the reduced log-likelihood. Consequently, the maximum of $\mathcal{L}_{\mathrm{red}}$ over $U$ must lie in its interior.
To this end, we define the displacement from the center of $U$ by $v=(\mu_{\mathrm{L}}+R,\mu_{\mathrm{R}},w_{\mathrm{L}}-1/3)^\top$.
Using the gradient formula~\eqref{eqn:gradient_formula} and the assignment-error bounds~\eqref{eq:overlapbound}, we obtain, uniformly on $U$,
\begin{align}
    \nabla\mathcal{L}_{\mathrm{red}} =-\operatorname{diag}\left( \frac{1}{3},\frac{2}{3}, \frac{1}{w_{\mathrm{L}}(1-w_{\mathrm{L}})} \right)v+O(e^{-cR^2}).
\end{align}
Consequently,
\begin{align}
    v^\top\nabla\mathcal{L}_{\mathrm{red}}
    \leq -\frac{1}{3}\|v\|^2
    +O(e^{-cR^2})\|v\|<0
\end{align}
on the boundary of $U$ for all sufficiently large $R$, since $U$ has a fixed positive radius. Thus, the directional derivative along the inward direction $-v$ is strictly positive at every boundary point.

By compactness of $U$ and continuity of $\mathcal{L}_{\mathrm{red}}$, a maximizer over $U$ exists. Since no boundary point can be a maximizer, it must lie in the interior of $U$ and is therefore a local maximum of the reduced log-likelihood. In particular, it satisfies the stationarity conditions~\eqref{eq:reduced_stationarity} and hence, as shown above, satisfies~\eqref{eq:betaR}.
\end{proof}

\subsection{Curvature of the reduced likelihood}

We next characterize the local geometry of the reduced population log-likelihood. Since the reduced model has three independent parameters $(\mu_{\mathrm{L}},\mu_{\mathrm{R}},w_{\mathrm{L}})$, its Hessian $H_{\mathrm{red}}:=\nabla^2\mathcal{L}_{\mathrm{red}}$ is a $3\times3$ matrix. The gradient of the responsibility with respect to the same three parameters is
\begin{align}
    \nabla\tau(Y)=\tau(Y)(1-\tau(Y))\boldsymbol{a}(Y),
\end{align}
where $\boldsymbol{a}(Y)=\left(Y-\mu_{\mathrm{L}},\, -(Y-\mu_{\mathrm{R}}),\, 1 / \left[ w_{\mathrm{L}}(1-w_{\mathrm{L}})\right]\right)^\top$.
Consequently, differentiating~\eqref{eqn:gradient_formula} with respect to $(\mu_{\mathrm{L}},\mu_{\mathrm{R}},w_{\mathrm{L}})$, the Hessian can be decomposed as
\begin{align}\label{eq:Hred_decomposition}
    H_{\mathrm{red}}=H_0+H_1,
\end{align}
where
\begin{align}\label{eq:H0}
    H_0=-\mathbb{E}_{Y \sim p^\star} \left[\operatorname{diag}\left(\tau(Y), 1-\tau(Y), \frac{\tau(Y)}{w_{\mathrm{L}}^2} +\frac{1-\tau(Y)}{(1-w_{\mathrm{L}})^2} \right)\right],
\end{align}
is the diagonal contribution obtained by treating the responsibilities as fixed, and
\begin{align}\label{eq:H1}
    H_1= \mathbb{E}_{Y \sim p^\star}\left[ \tau(Y)(1-\tau(Y))\boldsymbol{a}(Y)\boldsymbol{a}(Y)^\top \right].
\end{align}
accounts for the dependence of the responsibilities on the fitted parameters.
Specifically, since $0<\tau(y)<1$ for every $y\in\mathbb{R}$ and $0<w_{\mathrm{L}}<1$, the diagonal matrix $H_0$ has strictly negative diagonal entries and is therefore negative definite. In contrast, $H_1$ is positive semidefinite and accounts for the uncertainty in the component assignments. The following lemma establishes that the contribution of $H_1$ becomes negligible as $R\to\infty$.

\begin{lemma}[Negative definiteness of the reduced Hessian]
\label{lem:reduced_hessian}
At the stationary point constructed in Lemma~\ref{lem:reduced_stationary}, the reduced Hessian~\eqref{eq:Hred_decomposition} satisfies
\begin{align}\label{eq:Hred}
    H_{\mathrm{red}} = -\operatorname{diag}(1/3,2/3,9/2) + O(e^{-cR^2}),
\end{align}
for some constant $c>0$. In particular, $H_{\mathrm{red}}$ is negative definite for all sufficiently large $R$.
\end{lemma}

\begin{proof}
By Lemma~\ref{lem:assignment_error} and the inequality $\tau(Y)(1-\tau(Y))\leq|\varepsilon|$, the entries of $H_1$ decay exponentially, yielding $H_1=O(e^{-cR^2})$. At the stationary point, the weight stationarity condition $\mathbb{E}[\tau(Y)]=w_{\mathrm{L}}$ implies that \eqref{eq:H0} reduces to
\begin{align}
    \label{eqn:H_0_stationarity}
    H_0=-\operatorname{diag}\left( w_{\mathrm{L}},  1-w_{\mathrm{L}}, \frac{1}{w_{\mathrm{L}}(1-w_{\mathrm{L}})} \right).
\end{align}
By Lemma~\ref{lem:reduced_stationary}, $w_{\mathrm{L}}=1/3+O(e^{-cR^2})$, and hence $H_0=-\operatorname{diag}(1/3,2/3,9/2)  + O(e^{-cR^2})$. Combining the bounds on $H_0$ and $H_1$ establishes \eqref{eq:Hred}.
\end{proof}

Thus, the Hessian of the reduced two-component log-likelihood at the stationary point constructed in Lemma~\ref{lem:reduced_stationary} is negative definite.

\subsection{Curvature of the full likelihood}

We next characterize the full likelihood Hessian. To distinguish the directions associated with the reduced model~\eqref{eqn:reduced_likelhood} from those associated with the two coincident components, we parameterize the full model as
\begin{align}
    \boldsymbol{\mu}
    &=(\mu_{\mathrm{L}}+(1-\alpha)h, \mu_{\mathrm{L}}-\alpha h,\mu_{\mathrm{R}}),\\ \boldsymbol{\pi}
    &=(\alpha w_{\mathrm{L}}, (1-\alpha)w_{\mathrm{L}},1-w_{\mathrm{L}}),
\end{align}
where $h$ is the separation between the two left means and $\alpha\in(0,1)$ determines the division of their aggregate weight. The full model has five independent parameters $(\mu_{\mathrm{L}},\mu_{\mathrm{R}},w_{\mathrm{L}},h,\alpha)$. We denote by $H_{\rm full}$ the Hessian of the population log-likelihood in these coordinates.

\begin{lemma}[Curvature of the full likelihood]
\label{lem:full_hessian}
For all sufficiently large $R$, the Hessian $H_{\rm full}$ at the constructed stationary point has exactly three negative eigenvalues, one positive eigenvalue, and one zero eigenvalue.
\end{lemma}

\begin{proof}
When $h=0$, the full likelihood coincides with the reduced likelihood and is independent of $\alpha$. Consequently, the Hessian restricted to $(\mu_{\mathrm{L}},\mu_{\mathrm{R}},w_{\mathrm{L}})$ is precisely $H_{\mathrm{red}}$, and the second derivatives involving $\alpha$ and these three parameters vanish, as does the second derivative in $\alpha$.
\begin{align}
    \left.\frac{\partial\mathcal{L}}{\partial\alpha}\right|_{h=0}
    &=0,\\    \left.\frac{\partial^2\mathcal{L}}{\partial\alpha^2}\right|_{h=0}
    &=0,\\    \left.\frac{\partial^2\mathcal{L}}{\partial\alpha\partial x}\right|_{h=0}
    &=0,\qquad x\in\{\mu_{\mathrm{L}},\mu_{\mathrm{R}},w_{\mathrm{L}}\}.
\end{align}

Moreover, under the above parameterization, the fitted density is given by
\begin{align}
    q_\theta(y)
    &=\alpha w_{\mathrm{L}}
    \phi(y-\mu_{\mathrm{L}}-(1-\alpha)h)\nonumber\\
    &\quad+(1-\alpha)w_{\mathrm{L}} \phi(y-\mu_{\mathrm{L}}+\alpha h)\nonumber\\
    &\quad+(1-w_{\mathrm{L}})\phi(y-\mu_{\mathrm{R}}).
\end{align}
Differentiating with respect to $h$ yields
\begin{align}
    \frac{\partial q_\theta(y)}{\partial h}
    &=\alpha(1-\alpha)w_{\mathrm{L}} \Big[ \phi'(y-\mu_{\mathrm{L}}+\alpha h)\nonumber\\
    &\qquad\qquad -\phi'(y-\mu_{\mathrm{L}}-(1-\alpha)h) \Big].
\end{align}
Consequently, at $h=0$, the two terms cancel, yielding
\begin{align}
    \left.\frac{\partial q_\theta(y)} {\partial h}\right|_{h=0}=0.
\end{align}
Hence,
\begin{align}
    \left.\frac{\partial\mathcal{L}} {\partial h}\right|_{h=0}=0
\end{align}
for any values of the remaining parameters. Differentiating this identity with respect to these parameters shows that all mixed second derivatives involving $h$ vanish at $h=0$.

It follows that
\begin{align}\label{eq:dup_hessian}
    H_{\rm full} =
    \begin{pmatrix}
        H_{\mathrm{red}}&0&0\\
        0&\kappa&0\\
        0&0&0
    \end{pmatrix},
\end{align}
where, using the splitting curvature identity \eqref{eq:curv},
\begin{align}\label{eq:kappa}
    \kappa=\left.\frac{\partial^2\mathcal{L}}{\partial h^2}\right|_{h=0} = w_{\mathrm{L}}\alpha(1-\alpha)G_{\theta_R}''(\mu_{\mathrm{L}}).
\end{align}

Proposition~\ref{prop:stationary_structure} gives $G_{\theta_R}''(\mu_{\mathrm{L}})>0$. Since $w_{\mathrm{L}}>0$ and $0<\alpha<1$, \eqref{eq:kappa} implies $\kappa>0$.
Thus, $H_{\rm full}$ has exactly three negative eigenvalues, one positive eigenvalue, and one zero eigenvalue.
\end{proof}

\subsection{Characterization of the unstable EM eigenvalue}

\begin{lemma}[Unstable EM eigenvalue]
\label{lem:unstable_eigenvalue}
For all sufficiently large $R$, the population EM Jacobian $J(\theta_R)$ has exactly one eigenvalue $\lambda_R>1$, associated with the direction separating the two coincident means. Moreover, the splitting eigenvalue and instability gap are given by \eqref{eq:split} and \eqref{eq:instability_gap}, respectively.
\end{lemma}

\begin{proof}
By the EM information identity
\citep{xujordan1996,louis1982finding}, at the stationary
point $\theta_R$,
\begin{align}
    J(\theta_R)=I_5+I_{\mathrm{c}}^{-1}H_{\mathrm{full}},
\end{align}
where $I_{\mathrm{c}}$ is the negative Hessian of the EM auxiliary function at stationarity. In the original mean and weight coordinates, using the stationarity condition $\mathbb{E}[\gamma_j(Y)]=\pi_j$, it is given by
\begin{align}
    I_{\mathrm{c}}^{\mathrm{orig}} =
    \begin{pmatrix}
        \operatorname{diag}(\boldsymbol{\pi}) & 0\\
        0 & \operatorname{diag}(\boldsymbol{\pi}^{-1})
    \end{pmatrix},
\end{align}
where the weight perturbations are restricted to the tangent space of the simplex. Transforming to the coordinates $(\mu_{\mathrm{L}},\mu_{\mathrm{R}}, w_{\mathrm{L}},h,\alpha)$ at $h=0$ yields
\begin{align}
    I_{\mathrm{c}}=\operatorname{diag}\left( w_{\mathrm{L}},1-w_{\mathrm{L}}, \frac{1}{w_{\mathrm{L}}(1-w_{\mathrm{L}})}, w_{\mathrm{L}}\alpha(1-\alpha), \frac{w_{\mathrm{L}}}{\alpha(1-\alpha)} \right).
\end{align}
Let $I_{\mathrm{c,red}}$ denote its upper-left $3\times3$ block. Using the block-diagonal structure of $H_{\mathrm{full}}$ in~\eqref{eq:dup_hessian}, we obtain
\begin{align}
    J(\theta_R)=
    \begin{pmatrix}
        I_3+I_{\mathrm{c,red}}^{-1}H_{\mathrm{red}} & 0 & 0\\
        0 & 1+\dfrac{\kappa}
        {w_{\mathrm{L}}\alpha(1-\alpha)} & 0\\
        0 & 0 & 1
    \end{pmatrix}.
\end{align}

Recall from~\eqref{eq:Hred_decomposition} that $H_{\mathrm{red}} = H_0 + H_1$,  where $H_0$ at the stationarity point is given by~\eqref{eqn:H_0_stationarity}. In particular, at stationarity, $H_0=-I_{\mathrm{c,red}}$, and hence, by~\eqref{eq:Hred_decomposition}, the first block reduces to $J_{\mathrm{red}} =I_{\mathrm{c,red}}^{-1}H_1$. Since $H_1$ is positive semidefinite and $H_1=O(e^{-cR^2})$ by Lemma~\ref{lem:reduced_hessian}, while $I_{\mathrm{c,red}}^{-1}$ remains bounded, the three eigenvalues of $J_{\mathrm{red}}$ are nonnegative and converge exponentially to zero. In particular, they are strictly smaller than one for all sufficiently large $R$.

By~\eqref{eq:kappa}, the eigenvalue associated with
the splitting direction $h$ is
\begin{align}
    \lambda_R =1+\frac{\kappa}{w_{\mathrm{L}}\alpha(1-\alpha)} =1+G_{\theta_R}''(\mu_{\mathrm{L}}).
\end{align}
By the definition of $G_{\theta_R}$ and the identity $\phi''(x)=(x^2-1)\phi(x)$, we obtain
\begin{align}
    G_{\theta_R}''(\mu_{\mathrm{L}})
    &=\mathbb{E}_{Y\sim p^\star}\left[
        \frac{\phi''(Y-\mu_{\mathrm{L}})}{q_{\theta_R}(Y)}
    \right]\nonumber\\
    &=\mathbb{E}_{Y\sim p^\star}\left[
        \frac{\phi(Y-\mu_{\mathrm{L}})}{q_{\theta_R}(Y)}
        \big((Y-\mu_{\mathrm{L}})^2-1\big)
    \right]\nonumber\\
    &=\frac{1}{w_{\mathrm{L}}}
    \mathbb{E}_{Y\sim p^\star}\left[
        \tau(Y)\big((Y-\mu_{\mathrm{L}})^2-1\big)
    \right],
\end{align}
where the last equality follows from the definition of $\tau(Y)$. Using the weight stationarity condition $\mathbb{E}[\tau(Y)]=w_{\mathrm{L}}$, we obtain
\begin{align}
    \lambda_R =1+G_{\theta_R}''(\mu_{\mathrm{L}}) = \frac{\mathbb{E}[\tau(Y)(Y-\mu_{\mathrm{L}})^2]} {w_{\mathrm{L}}},
\end{align}
establishing~\eqref{eq:split} and~\eqref{eq:instability_gap}. Since $G_{\theta_R}''(\mu_{\mathrm{L}})>0$ by Proposition~\ref{prop:stationary_structure}, $\lambda_R$ is the unique unstable eigenvalue.
The splitting eigenvalue is independent of $\alpha$. Replacing expectations by sample averages yields the empirical counterpart in~\eqref{eq:emp-gap}.
\end{proof}

\subsection{Asymptotic scaling of the instability gap}

\begin{lemma}[Asymptotic instability gap]
\label{lem:asymptotic_gap}
For fixed $a>0$, the instability gap in \eqref{eq:instability_gap} satisfies
\begin{align}
    \Delta_R\sim\frac{\sqrt{\pi}}{8} R \exp\left(-\frac{(R/2-a)^2}{2}\right), \qquad \text{as} \; R\to\infty. 
\end{align}
\end{lemma}

\begin{proof}
We divide the proof into four steps.

\paragraph{Step 1: Representation of the instability gap.}
By the mean and weight stationarity conditions following~\eqref{eqn:gradient_formula}, $\mathbb{E}[\tau(Y)(Y-\mu_{\mathrm{L}})]=0$, and $\mathbb{E}[\tau(Y)]=w_{\mathrm{L}}$. Consequently,
\begin{align}\label{eq:mean_correction}
    \mu_{\mathrm{L}}+R = \frac{\mathbb{E}[\tau(Y)(Y+R)]}{w_{\mathrm{L}}}.
\end{align}
Expanding~\eqref{eq:instability_gap} around the true mean $-R$ and using~\eqref{eq:mean_correction} gives
\begin{align}\label{eq:overlap_moments}
    \Delta_R
    &=\frac{\mathbb{E}[\tau(Y)((Y-\mu_{\mathrm{L}})^2-1)]}
    {w_{\mathrm{L}}}\nonumber\\
    &=\frac{\mathbb{E}[\tau(Y)((Y+R)^2-1)]}
    {w_{\mathrm{L}}}
    -(\mu_{\mathrm{L}}+R)^2.
\end{align}

\paragraph{Step 2: Decomposition over the true components.}
Since $Y+R\mid X=-R\sim\mathcal{N}(0,1)$, for either $f(z)=z$ or $f(z)=z^2-1$, we have $\mathbb{E}[f(Y+R)\mid X=-R]=0$. Consequently,
\begin{align}
    &\mathbb{E}[\tau(Y)f(Y+R)\mid X=-R]\nonumber\\
    &\quad=\mathbb{E}[f(Y+R)\mid X=-R] -\mathbb{E}[(1-\tau(Y))f(Y+R)\mid X=-R]
    \nonumber\\
    &\quad=-\mathbb{E}[(1-\tau(Y))f(Y+R)\mid X=-R].
\end{align}
Since $X$ is uniformly distributed over $\{-R,-a,a\}$, the law of total expectation gives
\begin{align}
    &\mathbb{E}[\tau(Y)f(Y+R)]\nonumber\\
    &\quad=\frac{1}{3}\sum_{m\in\{-R,-a,a\}}
    \mathbb{E}[\tau(Y)f(Y+R)\mid X=m]\nonumber\\
    &\quad=\frac{1}{3}\Big(
        \mathbb{E}[\tau(Y)f(Y+R)\mid X=-a] +\mathbb{E}[\tau(Y)f(Y+R)\mid X=a]-\mathbb{E}[(1-\tau(Y))f(Y+R)\mid X=-R] \Big).
\end{align}
Using $Y\mid X=m\sim\mathcal{N}(m,1)$, we obtain
\begin{align}
    &\mathbb{E}[\tau(Y)f(Y+R)]\nonumber\\
    &\quad=\frac{1}{3}\int_{\mathbb{R}}f(y+R) \Big[\tau(y)\phi(y+a)+\tau(y)\phi(y-a) - (1-\tau(y))\phi(y+R) \Big]\,\mathrm{d}y. \label{eqn:expectation_decomposition}
\end{align}

\paragraph{Step 3: Asymptotic evaluation of the expectations.}
Recall from~\eqref{eq:logistic} that $\tau(y)=(1+e^{D(y-b)})^{-1}$. By~\eqref{eq:betaR},
\begin{align}\label{eq:bR}
    D= R+O(e^{-cR^2}), \qquad \quad 
    b = -\frac{R}{2}-\frac{\log 2}{R}+o(R^{-1}).
\end{align}
Let $s=-a-b$ and $t=b+R$ denote the distances of the true means $-a$ and $-R$ from the crossover point $b$, respectively. Changing variables of~\eqref{eqn:expectation_decomposition} according to $x=D(y-b)$ yields
\begin{align}\label{eq:overlap_integral}
    &\mathbb{E}[\tau(Y)f(Y+R)]\nonumber\\
    &\quad=\frac{1}{3D}\int_{\mathbb{R}} \frac{f(t+x/D)e^{-x^2/(2D^2)}}{1+e^x} \times\Big[
        \phi(s)e^{sx/D}
        +\phi(s+2a)e^{(s+2a)x/D}
        -\phi(t)e^{(1-t/D)x}
    \Big]\,\mathrm{d}x.
\end{align}
By~\eqref{eq:bR}, $s/D \to1/2$, $t/D \to 1/2$, and $t-s\to a>0$.
Therefore, $\phi(s+2a)=o(\phi(s))$ and $\phi(t)=o(\phi(s))$, so only the first term in the brackets contributes to the leading-order asymptotics.

Taking $f(z)=z^2-1$ in~\eqref{eq:overlap_integral}, and using $t/R\to1/2$ and $D/R\to1$, dominated convergence gives
\begin{align}\label{eq:quadratic_overlap}
    &\mathbb{E}[\tau(Y)((Y+R)^2-1)]\nonumber\\
    &\qquad\sim\frac{R\phi(s)}{12}    \int_{\mathbb{R}}\frac{e^{x/2}}{1+e^x}\,\mathrm{d}x =\frac{\pi}{12}R\phi(s),
\end{align}
where the last equality follows from Euler's beta integral. 
Similarly, taking $f(z)=z$ in~\eqref{eq:overlap_integral} gives
\begin{align}
    \mathbb{E}[\tau(Y)(Y+R)]=O(\phi(s)).
\end{align}
Together with~\eqref{eq:mean_correction} and $w_{\mathrm{L}}\to1/3$, this implies
\begin{align}
    (\mu_{\mathrm{L}}+R)^2 = O(\phi(s)^2)=o(R\phi(s)).
\end{align}

\paragraph{Step 4: Asymptotic instability gap.}
Substituting~\eqref{eq:quadratic_overlap} into~\eqref{eq:overlap_moments} and using $w_{\mathrm{L}}\to1/3$ yields $\Delta_R\sim\frac{\pi}{4}R\phi(s)$.
Finally, by~\eqref{eq:bR}, $s=R/2-a+(\log 2)/R+o(R^{-1})$, and hence
\begin{align}
    \frac{\phi(s)}{\phi(R/2-a)} \to\exp\left(-\frac{\log 2}{2}\right) = \frac{1}{\sqrt{2}}.
\end{align}
Therefore,
\begin{align}
    \Delta_R \sim \frac{\pi}{4\sqrt{2}}R\phi(R/2-a) =\frac{\sqrt{\pi}}{8}R \exp\left(-\frac{(R/2-a)^2}{2}\right).
\end{align}
\end{proof}

\section{Proof of Theorem~\ref{thm:finite}: finite-sample local maxima}\label{app:finite}

\paragraph{Notation.}
Throughout this section, we write $x=(\mu_{\mathrm{L}},\mu_{\mathrm{R}},w_{\mathrm{L}})$ for the three parameters of the reduced two-component model~\eqref{eqn:reduced_likelhood}, $x_0=(-R,0,1/3)$ for the limiting configuration around which we perform our analysis, and $\bar{x}$ for the population stationary point constructed in Lemma~\ref{lem:reduced_stationary}. We work in the neighborhood $U$ of $x_0$ introduced in Lemma~\ref{lem:assignment_error}.

Let $(X_i,Z_i)_{i=1}^n$ be independent copies of $(X,Z)$, where $X$ is uniformly distributed over $\{-R,-a,a\}$, $Z\sim\mathcal{N}(0,1)$ is independent of $X$, and $Y_i=X_i+Z_i$ are the observed samples. For a function $f$, we denote its population and empirical averages by
\begin{align}
    Pf&=\mathbb{E}_{X,Z}[f(X,Y,Z)],
    \label{eq:population_average}\\
    P_nf&=\frac{1}{n}\sum_{i=1}^n f(X_i,Y_i,Z_i),
    \label{eq:empirical_average}
\end{align}
where the expectation is taken over independent random variables $X\sim\mathrm{Unif}(\{-R,-a,a\})$ and $Z\sim\mathcal{N}(0,1)$, with $Y=X+Z$. Throughout, we consider the joint limit $n,R\to\infty$, with $a>0$ fixed, without imposing any restriction on their relative growth rates.

Let $\ell_{\mathrm{red}}(y;x)$ denote the reduced log-likelihood for a single observation,
\begin{align}\label{eq:per_observation_likelihood}
    \ell_{\mathrm{red}}(y;x) = \log\left(w_{\mathrm{L}}\phi(y-\mu_{\mathrm{L}}) + (1-w_{\mathrm{L}})\phi(y-\mu_{\mathrm{R}})\right).
\end{align}
Accordingly, the reduced population and empirical log-likelihoods are given by
\begin{align}
    \mathcal{L}_{\mathrm{red}}(x)
    &=P\ell_{\mathrm{red}}(\cdot;x),
    \label{eq:population_reduced_likelihood}\\
    \widehat{\mathcal{L}}_{\mathrm{red}}(x)
    &=P_n\ell_{\mathrm{red}}(\cdot;x).
    \label{eq:empirical_reduced_likelihood}
\end{align}
The corresponding population and empirical stationary
points, denoted by $\bar{x}$ and $\widehat{x}$,
respectively, satisfy
\begin{align}
    P\nabla_x\ell_{\mathrm{red}}(\cdot;\bar{x})&=0,
    \label{eq:population_reduced_stationarity}\\
    P_n\nabla_x\ell_{\mathrm{red}}(\cdot;\widehat{x})&=0.
    \label{eq:empirical_reduced_stationarity}
\end{align}
To express the population and empirical instability gaps in a unified manner, we define
\begin{align}\label{eq:gap_function}
    g(y;x) = \frac{\tau(y;x)}{w_{\mathrm{L}}} \left[(y-\mu_{\mathrm{L}})^2-1\right],
\end{align}
where $\tau(y;x)$ denotes the responsibility of the left component evaluated at the reduced parameters $x$.
By~\eqref{eq:instability_gap} and~\eqref{eq:emp-gap}, the population and empirical instability gaps are given by
\begin{align}
    \Delta_R&=Pg(\cdot;\bar{x}),
    \label{eq:population_gap_average}\\
    \widehat{\Delta}_{n,R}&=P_ng(\cdot;\widehat{x}).
    \label{eq:empirical_gap_average}
\end{align}

\paragraph{Assigned-label approximation.}
To exploit the asymptotic separation between the
left and right groups of true components, we introduce
the assigned-label log-likelihood
\begin{align}\label{eq:assigned_label_likelihood}
    \ell_0(X,Y;x)=
    \begin{cases}
        \log(w_{\mathrm{L}}\phi(Y-\mu_{\mathrm{L}})),
        & X=-R,\\
        \log((1-w_{\mathrm{L}})\phi(Y-\mu_{\mathrm{R}})),
        & X=\pm a.
    \end{cases}
\end{align}
Similarly, we define
\begin{align}\label{eq:assigned_label_gap}
    g_0(X,Z;x)
    =\frac{\mathbf{1}_{\{X=-R\}}}{w_{\mathrm{L}}}
    \left[(Z-(\mu_{\mathrm{L}}+R))^2-1\right].
\end{align}
As $R\to\infty$, the exponentially small assignment error established in Lemma~\ref{lem:assignment_error} allows us to approximate $\ell_{\mathrm{red}}$ and $g$, as well as their derivatives needed below, by $\ell_0$ and $g_0$, respectively.

\paragraph{Proof strategy.}
Our analysis builds on the population results established
in Appendix~\ref{app:slow} and proceeds in three steps.
First, using the exponentially small assignment error
established in Lemma~\ref{lem:assignment_error}, we show
that the reduced empirical log-likelihood is uniformly
strongly concave on $U$ with probability tending to one.
This establishes the existence and uniqueness of an
empirical stationary point $\widehat{x}$ in $U$, together
with its root-$n$ localization around $\bar{x}$.

Second, we characterize the statistical fluctuations of the empirical instability gap $\widehat{\Delta}_{n,R}$ around its population counterpart $\Delta_R$.
We separate the fluctuations at the population stationary point from the effect of estimating the reduced parameters, and show that the latter is asymptotically negligible. This yields an asymptotic linear representation and the limiting distribution of the empirical instability gap.

Finally, using the block structure of the full Hessian
in~\eqref{eq:dup_hessian}, we relate the sign of
$\widehat{\Delta}_{n,R}$ to the local geometry of the
empirical likelihood. Combining this characterization
with the asymptotic distribution of the empirical
instability gap establishes the probability that the
population saddle becomes a suboptimal empirical local
maximum.

\subsection{Existence and localization of an empirical stationary point}
The following auxiliary lemma establishes the derivative identities and uniform approximation bounds needed for the subsequent empirical analysis.

\begin{lemma}[Bounds for the assigned-label approximation]
\label{lem:assigned_label_derivatives}
Let $\ell_{\mathrm{red}}$ and $\ell_0$ be defined
in~\eqref{eq:per_observation_likelihood}
and~\eqref{eq:assigned_label_likelihood}, respectively.
Their gradient and Hessian differences satisfy
\begin{align}
    \nabla_x(\ell_{\mathrm{red}}-\ell_0)
    &=\varepsilon\boldsymbol{a}(Y),
    \label{eq:score_difference}\\
    \nabla_x^2(\ell_{\mathrm{red}}-\ell_0)
    &=\tau(Y)(1-\tau(Y))
    \boldsymbol{a}(Y)\boldsymbol{a}(Y)^\top
    +\varepsilon\nabla_x\boldsymbol{a}(Y),
    \label{eq:hessian_difference}
\end{align}
where $\boldsymbol{a}(Y)=\left(Y-\mu_{\mathrm{L}},\,
-(Y-\mu_{\mathrm{R}}),\,
1/[w_{\mathrm{L}}(1-w_{\mathrm{L}})]\right)^\top$.
Moreover, for some constant $c>0$,
\begin{align}
    P\sup_{x\in U}
    \|\nabla_x(\ell_{\mathrm{red}}-\ell_0)\|^2
    &=O(e^{-cR^2}),
    \label{eq:score_approximation}\\
    P\sup_{x\in U}
    \|\nabla_x^2(\ell_{\mathrm{red}}-\ell_0)\|_{\mathrm{op}}
    &=O(e^{-cR^2}).
    \label{eq:hessian_approximation}
\end{align}
Similarly, the functions $g$ and $g_0$ defined
in~\eqref{eq:gap_function} and~\eqref{eq:assigned_label_gap},
respectively, satisfy
\begin{align}
    P\sup_{x\in U}|g-g_0|^2
    &=O(e^{-cR^2}),
    \label{eq:gap_approximation}\\
    P\sup_{x\in U}\|\nabla_x(g-g_0)\|
    &=O(e^{-cR^2}).
    \label{eq:gap_gradient_approximation}
\end{align}
Finally, letting
$\widehat{p}_{\mathrm{L}}=P_n\mathbf{1}_{\{X=-R\}}$,
the empirical assigned-label Hessian is given by
\begin{align}\label{eq:assigned_label_empirical_hessian}
    \nabla_x^2 P_n\ell_0
    =-\operatorname{diag}\left(
        \widehat{p}_{\mathrm{L}},
        1-\widehat{p}_{\mathrm{L}},
        \frac{\widehat{p}_{\mathrm{L}}}{w_{\mathrm{L}}^2}
        +\frac{1-\widehat{p}_{\mathrm{L}}}{(1-w_{\mathrm{L}})^2}
    \right).
\end{align}
\end{lemma}

\begin{proof}
Differentiating~\eqref{eq:per_observation_likelihood} and~\eqref{eq:assigned_label_likelihood} with respect to $x=(\mu_{\mathrm{L}},\mu_{\mathrm{R}},w_{\mathrm{L}})$ gives
\begin{align}
    \nabla_x\ell_{\mathrm{red}}
    &=
    \begin{pmatrix}
        \tau(Y)(Y-\mu_{\mathrm{L}})\\
        (1-\tau(Y))(Y-\mu_{\mathrm{R}})\\
        \dfrac{\tau(Y)}{w_{\mathrm{L}}}
        -\dfrac{1-\tau(Y)}{1-w_{\mathrm{L}}}
    \end{pmatrix},
    \qquad
    \nabla_x\ell_0
    =
    \begin{pmatrix}
        \mathbf{1}_{\{X=-R\}}(Y-\mu_{\mathrm{L}})\\
        \mathbf{1}_{\{X\neq-R\}}(Y-\mu_{\mathrm{R}})\\
        \dfrac{\mathbf{1}_{\{X=-R\}}}{w_{\mathrm{L}}}
        -\dfrac{\mathbf{1}_{\{X\neq-R\}}}{1-w_{\mathrm{L}}}
    \end{pmatrix}.
    \label{eq:assigned_label_gradients}
\end{align}
Recalling that $\varepsilon=\tau(Y)-\mathbf{1}_{\{X=-R\}}$,
their difference is given by
\begin{align}
    \nabla_x(\ell_{\mathrm{red}}-\ell_0)
    =\varepsilon
    \begin{pmatrix}
        Y-\mu_{\mathrm{L}}\\
        -(Y-\mu_{\mathrm{R}})\\
        \dfrac{1}{w_{\mathrm{L}}(1-w_{\mathrm{L}})}
    \end{pmatrix}
    =\varepsilon\boldsymbol{a}(Y),
\end{align}
establishing~\eqref{eq:score_difference}.
Differentiating once more gives
\begin{align}
    \nabla_x^2(\ell_{\mathrm{red}}-\ell_0)
    =\boldsymbol{a}(Y)(\nabla_x\varepsilon)^\top
    +\varepsilon\nabla_x\boldsymbol{a}(Y).
\end{align}
Since $\mathbf{1}_{\{X=-R\}}$ does not depend on the
fitted parameters,
\begin{align}\label{eq:assignment_error_gradient}
    \nabla_x\varepsilon
    =\nabla_x\tau(Y)
    =\tau(Y)(1-\tau(Y))\boldsymbol{a}(Y),
\end{align}
which establishes~\eqref{eq:hessian_difference}.

\paragraph{Derivative identities for the instability gap.}
By the definitions of $g$ and $g_0$ in~\eqref{eq:gap_function} and~\eqref{eq:assigned_label_gap}, respectively, and noting that $Y=Z-R$ whenever $X=-R$, we have
\begin{align}\label{eq:gap_difference}
    g(Y;x)-g_0(X,Z;x)
    =\frac{\varepsilon}{w_{\mathrm{L}}}
    \left[(Y-\mu_{\mathrm{L}})^2-1\right].
\end{align}
Differentiating with respect to $x$ gives
\begin{align}\label{eq:gap_gradient_difference}
    \nabla_x(g-g_0) = \frac{\nabla_x\varepsilon}{w_{\mathrm{L}}} \left[(Y-\mu_{\mathrm{L}})^2-1\right] + \varepsilon
    \begin{pmatrix}
        -2(Y-\mu_{\mathrm{L}})/w_{\mathrm{L}}\\
        0\\
        -[(Y-\mu_{\mathrm{L}})^2-1]/w_{\mathrm{L}}^2
    \end{pmatrix},
\end{align}
where $\nabla_x\varepsilon$ is given by~\eqref{eq:assignment_error_gradient}.

\paragraph{Uniform exponential approximation bounds.}
Since $|\varepsilon|\leq1$ and
$\tau(Y)(1-\tau(Y))\leq|\varepsilon|$, the identities~\eqref{eq:score_difference}, \eqref{eq:hessian_difference}, \eqref{eq:gap_difference}, and~\eqref{eq:gap_gradient_difference} imply that all four differences are bounded in norm by $C|\varepsilon|(1+R+|Z|)^3$, uniformly on $U$, for some constant $C>0$. Here, we have used that the weights are bounded away from zero and one on $U$, and that both $|Y-\mu_{\mathrm{L}}|$ and $|Y-\mu_{\mathrm{R}}|$ are bounded by $C(1+R+|Z|)$.

Let $\varepsilon_U=\sup_{x\in U}|\varepsilon|$. By Lemma~\ref{lem:assignment_error}, $P\varepsilon_U=O(e^{-cR^2})$. Since $\varepsilon_U\leq1$, the Cauchy--Schwarz inequality gives, for $k\in\{1,2\}$,
\begin{align}
    P\left[\varepsilon_U^k(1+R+|Z|)^{3k}\right]
    &\leq
    (P\varepsilon_U^{2k})^{1/2} \left(P(1+R+|Z|)^{6k}\right)^{1/2}
    \nonumber\\
    &\leq
    (P\varepsilon_U)^{1/2} \left(P(1+R+|Z|)^{6k}\right)^{1/2}
    \nonumber\\
    &=O(e^{-c'R^2}),
\end{align}
for some $c'>0$, since the Gaussian moments grow at most polynomially in $R$ and can therefore be absorbed into the exponential bound. This establishes~\eqref{eq:score_approximation}, \eqref{eq:hessian_approximation}, \eqref{eq:gap_approximation}, and~\eqref{eq:gap_gradient_approximation}.

\paragraph{Empirical assigned-label Hessian.}
Finally, differentiating the assigned-label gradient in~\eqref{eq:assigned_label_gradients} yields
\begin{align}\label{eq:assigned_label_hessian}
    \nabla_x^2\ell_0
    =-\operatorname{diag}\left(
        \mathbf{1}_{\{X=-R\}},
        \mathbf{1}_{\{X\neq-R\}},
        \frac{\mathbf{1}_{\{X=-R\}}}{w_{\mathrm{L}}^2}
        +\frac{\mathbf{1}_{\{X\neq-R\}}}{(1-w_{\mathrm{L}})^2}
    \right).
\end{align}
All mixed second derivatives vanish because each entry
of the assigned-label gradient depends only on its
corresponding parameter.
Taking the empirical average and using
$P_n\mathbf{1}_{\{X\neq-R\}}=1-\widehat{p}_{\mathrm{L}}$
establishes~\eqref{eq:assigned_label_empirical_hessian}.
\end{proof}

\begin{lemma}[Existence and localization of an empirical stationary point]
\label{lem:empirical_stationary}
Let $\bar{x}$ be the population stationary point constructed in Lemma~\ref{lem:reduced_stationary}. As $n,R\to\infty$, with probability tending to one, the reduced empirical likelihood admits a unique stationary point $\widehat{x}$ in $U$. Moreover,
\begin{align}\label{eq:rootn}
    \widehat{x}-\bar{x}=O_{\mathbb{P}}(n^{-1/2}),
\end{align}
and the reduced empirical Hessian at $\widehat{x}$ is negative definite on the event of existence described above.
\end{lemma}

\begin{proof}
We first establish that the reduced empirical log-likelihood \eqref{eq:empirical_reduced_likelihood} is uniformly strongly concave on $U$ with probability tending to one.
By the law of large numbers, $\widehat{p}_{\mathrm{L}}=P_n\mathbf{1}_{\{X=-R\}}\to1/3$ in probability. Consequently, by \eqref{eq:assigned_label_empirical_hessian} in Lemma~\ref{lem:assigned_label_derivatives}, the empirical assigned-label Hessian is uniformly negative definite on $U$ with probability tending to one. Moreover, by \eqref{eq:hessian_approximation} and Markov's inequality,
\begin{align}
    \sup_{x\in U} \|\nabla_x^2P_n(\ell_{\mathrm{red}}-\ell_0)\|_{\mathrm{op}} =o_{\mathbb{P}}(1).
\end{align}
Combining these two properties, there exists a constant $\eta>0$, independent of $n$ and $R$, such that, with probability tending to one,
\begin{align}\label{eq:empirical_strong_concavity}
    \nabla_x^2\widehat{\mathcal{L}}_{\mathrm{red}}(x) \preceq-\eta I_3,\qquad x\in U.
\end{align}

Next, by the population stationarity condition~\eqref{eq:population_reduced_stationarity}, $P\nabla_x\ell_{\mathrm{red}}(\cdot;\bar{x})=0$. Since the assigned-label score in \eqref{eq:assigned_label_gradients} has uniformly bounded second moments, the approximation bound \eqref{eq:score_approximation} implies that the same holds for the reduced score. Consequently, by Chebyshev's inequality,
\begin{align}\label{eq:empirical_score_bound}
    \nabla_x\widehat{\mathcal{L}}_{\mathrm{red}}(\bar{x})     =O_{\mathbb{P}}(n^{-1/2}).
\end{align}

Let $\widehat{x}$ be a maximizer of
$\widehat{\mathcal{L}}_{\mathrm{red}}$ over the compact set $U$.
By the strong concavity established
in~\eqref{eq:empirical_strong_concavity},
\begin{align}
    0
    &\leq \widehat{\mathcal{L}}_{\mathrm{red}}(\widehat{x})
          -\widehat{\mathcal{L}}_{\mathrm{red}}(\bar{x})
          \nonumber\\
    &\leq
    \nabla_x\widehat{\mathcal{L}}_{\mathrm{red}}(\bar{x})^\top
    (\widehat{x}-\bar{x})
    -\frac{\eta}{2}\|\widehat{x}-\bar{x}\|^2.
\end{align}
Hence, by~\eqref{eq:empirical_score_bound},
\begin{align}
    \|\widehat{x}-\bar{x}\|
    \leq\frac{2}{\eta}
    \|\nabla_x\widehat{\mathcal{L}}_{\mathrm{red}}(\bar{x})\|
    =O_{\mathbb{P}}(n^{-1/2}),
\end{align}
establishing~\eqref{eq:rootn}.

Since $\|\bar{x}-x_0\|\to 0$ by~\eqref{eq:betaR} and $U$
has a fixed positive radius, $\widehat{x}$ lies in the
interior of $U$ with probability tending to one.
Thus, it satisfies the empirical stationarity
condition~\eqref{eq:empirical_reduced_stationarity}.
Finally, the uniform strong concavity
in~\eqref{eq:empirical_strong_concavity} establishes its
uniqueness in $U$ and the negative definiteness of its Hessian.
\end{proof}

\subsection{Fluctuations of the empirical instability gap}

\begin{lemma}[Fluctuations of the empirical instability gap]
\label{lem:gap_fluctuations}
Let $\bar{x}$ and $\widehat{x}$ denote the population and empirical reduced stationary points constructed in Lemmas~\ref{lem:reduced_stationary} and~\ref{lem:empirical_stationary}, respectively. As $n,R\to\infty$,
\begin{align}\label{eq:gap_linear_representation}
    \widehat{\Delta}_{n,R}-\Delta_R
    =
    \frac{3}{n}\sum_{i=1}^n
    \mathbf{1}_{\{X_i=-R\}}(Z_i^2-1)
    +o_{\mathbb{P}}(n^{-1/2}).
\end{align}
Consequently,
\begin{align}
    \sqrt n(\widehat{\Delta}_{n,R}-\Delta_R)
    \Rightarrow\mathcal{N}(0,6).
\end{align}
\end{lemma}

\begin{proof}
By the definitions of the population and empirical instability gaps in~\eqref{eq:population_gap_average} and~\eqref{eq:empirical_gap_average}, respectively,
\begin{align}\label{eq:gap_decomposition}
    \widehat{\Delta}_{n,R}-\Delta_R = (P_n-P)g(\cdot;\bar{x}) + P_n\left[g(\cdot;\widehat{x})-g(\cdot;\bar{x})\right].
\end{align}
We analyze the two terms separately, showing that the first determines the limiting distribution, whereas the second is asymptotically negligible.

\paragraph{Step 1: Fluctuations at the population stationary point.}
By~\eqref{eq:betaR}, $\|\bar{x}-x_0\|\to 0$. Evaluating~\eqref{eq:assigned_label_gap} at $x_0=(-R,0,1/3)$ gives
\begin{align}
    g_0(X,Z;x_0) = 3\mathbf{1}_{\{X=-R\}}(Z^2-1).
\end{align}
Since the Gaussian noise has finite moments of all orders, the explicit expression~\eqref{eq:assigned_label_gap} and $\|\bar{x}-x_0\|\to 0$ imply
\begin{align}
    g_0(X,Z;\bar{x}) = g_0(X,Z;x_0)+o_{L^2}(1).
\end{align}
Combining this with the approximation bound \eqref{eq:gap_approximation} in Lemma~\ref{lem:assigned_label_derivatives} gives
\begin{align}
    g(Y;\bar{x}) = 3\mathbf{1}_{\{X=-R\}}(Z^2-1)+r_R,
\end{align}
where $Pr_R^2=o(1)$. By independence of the observations,
\begin{align}
    \mathbb{E}\left[ \left((P_n-P)r_R\right)^2 \right] =\frac{\operatorname{Var}(r_R)}{n} \leq\frac{Pr_R^2}{n} =o(n^{-1}).
\end{align}
Thus, by Chebyshev's inequality, $(P_n-P)r_R=o_{\mathbb{P}}(n^{-1/2})$. Since $X$ and $Z$ are independent and $\mathbb{E}[Z^2-1]=0$, we obtain
\begin{align}\label{eq:gap_population_fluctuations}
    (P_n-P)g(\cdot;\bar{x}) =\frac{3}{n}\sum_{i=1}^n \mathbf{1}_{\{X_i=-R\}}(Z_i^2-1) + o_{\mathbb{P}}(n^{-1/2}).
\end{align}

\paragraph{Step 2: Effect of estimating the stationary point.}
We next show that replacing $\bar{x}$ by $\widehat{x}$ does not affect the first-order fluctuations of the instability gap.
By the definition of $g_0$ in~\eqref{eq:assigned_label_gap},
\begin{align}
    P_ng_0(\cdot;x) = \frac{ C_n - 2(\mu_{\mathrm{L}}+R)B_n +(\mu_{\mathrm{L}}+R)^2\widehat{p}_{\mathrm{L}}}{w_{\mathrm{L}}},
\end{align}
where $\widehat{p}_{\mathrm{L}}=P_n\mathbf{1}_{\{X=-R\}}$ is defined in Lemma~\ref{lem:assigned_label_derivatives}, and
\begin{align}
    B_n&=P_n\left[\mathbf{1}_{\{X=-R\}}Z\right],\\
    C_n&=P_n\left[\mathbf{1}_{\{X=-R\}}(Z^2-1)\right].
\end{align}
By the law of large numbers and Chebyshev's inequality,
\begin{align}
    \widehat{p}_{\mathrm{L}}
    &=\frac13+o_{\mathbb{P}}(1),\\
    B_n,C_n&=O_{\mathbb{P}}(n^{-1/2}).
\end{align}
Differentiating the empirical average of $g_0$ yields
\begin{align}\label{eq:assigned_gap_empirical_gradient}
    P_n\nabla_xg_0(\cdot;x)
    =
    \begin{pmatrix}
        \dfrac{2(\mu_{\mathrm{L}}+R)\widehat{p}_{\mathrm{L}} - 2B_n }{w_{\mathrm{L}}}\\[6pt]
        0\\[4pt]
        -\dfrac{C_n-2(\mu_{\mathrm{L}}+R)B_n +(\mu_{\mathrm{L}}+R)^2\widehat{p}_{\mathrm{L}} }{w_{\mathrm{L}}^2}
    \end{pmatrix}.
\end{align}
By~\eqref{eq:betaR} and~\eqref{eq:rootn}, $\|\bar{x}-x_0\|=o(1)$ and $\|\widehat{x}-x_0\|=o_{\mathbb{P}}(1)$. Consequently, uniformly along the line segment $[\bar{x},\widehat{x}]$, $\mu_{\mathrm{L}}+R=o_{\mathbb{P}}(1)$ and $w_{\mathrm{L}}=1/3+o_{\mathbb{P}}(1)$. Together with~\eqref{eq:assigned_gap_empirical_gradient}, this implies
\begin{align}\label{eq:assigned_gap_gradient_bound}
    \sup_{x\in[\bar{x},\widehat{x}]} \|P_n\nabla_xg_0(\cdot;x)\| =o_{\mathbb{P}}(1).
\end{align}
Moreover, by the approximation bound \eqref{eq:gap_gradient_approximation} in Lemma~\ref{lem:assigned_label_derivatives} and Markov's inequality,
\begin{align}
    \sup_{x\in U} \|P_n\nabla_x(g-g_0)(\cdot;x)\| \leq P_n\sup_{x\in U}\|\nabla_x(g-g_0)\| = o_{\mathbb{P}}(1).
\end{align}
Combining this with~\eqref{eq:assigned_gap_gradient_bound} gives
\begin{align}\label{eq:empirical_gap_gradient_bound}
    \sup_{x\in[\bar{x},\widehat{x}]} \|P_n\nabla_xg(\cdot;x)\| = o_{\mathbb{P}}(1).
\end{align}
Therefore, by the mean value inequality and the root-$n$ localization~\eqref{eq:rootn},
\begin{align}\label{eq:plugin}
    \left|P_n[g(\cdot;\widehat{x}) - g(\cdot;\bar{x})]\right|
    &\leq
    \|\widehat{x}-\bar{x}\|    \sup_{x\in[\bar{x},\widehat{x}]} \|P_n\nabla_xg(\cdot;x)\|
    \nonumber\\
    &=o_{\mathbb{P}}(n^{-1/2}).
\end{align}

\paragraph{Combining the two terms.}
Substituting~\eqref{eq:gap_population_fluctuations} and~\eqref{eq:plugin} into~\eqref{eq:gap_decomposition} establishes~\eqref{eq:gap_linear_representation}.
Finally, by independence of $X$ and $Z$, the random variable $3\mathbf{1}_{\{X=-R\}}(Z^2-1)$ has zero mean and variance
\begin{align}
    9\mathbb{P}(X=-R)\mathbb{E}[(Z^2-1)^2] = 9\cdot\frac13\cdot2=6.
\end{align}
Since its distribution is independent of $R$, the central limit theorem and Slutsky's theorem yield
\begin{align}
    \sqrt{n}(\widehat{\Delta}_{n,R}-\Delta_R) \Rightarrow\mathcal{N}(0,6).
\end{align}
\end{proof}

\subsection{Characterization of empirical local maxima}
\begin{lemma}[Characterization of empirical local maxima]
\label{lem:empirical_local_maxima}
Let $\widehat{x}$ be the reduced empirical stationary point constructed in Lemma~\ref{lem:empirical_stationary}, and let $\widehat{\theta}$ be the corresponding three-component configuration obtained by duplicating its left component. With probability tending to one, the following statements hold:
\begin{enumerate}[label=(\roman*),leftmargin=*]
    \item If $\widehat{\Delta}_{n,R}<0$, then $\widehat{\theta}$ is a non-strict local maximum of the empirical likelihood.

    \item If $\widehat{\Delta}_{n,R}>0$, then $\widehat{\theta}$ is a strict saddle of the empirical likelihood.

    \item The stationary point $\widehat{\theta}$ is suboptimal. Specifically,
    \begin{align}\label{eq:subopt}
        \mathcal{L}_n(\theta^\star)-\mathcal{L}_n(\widehat{\theta})
        \xrightarrow{\mathbb{P}}
        \frac{2}{3} D_{\mathrm{KL}}(p_{\pm}\|\phi)>0,
    \end{align}
    where $p_{\pm}=(\phi(\cdot+a)+\phi(\cdot-a))/2$.
\end{enumerate}
\end{lemma}

\begin{proof}
The block Hessian structure \eqref{eq:dup_hessian} applies unchanged to the empirical likelihood. In the coordinates $(x,h,\alpha)$, at $(\widehat{x},0,\alpha)$, we have
\begin{align}
    \widehat{H}_{\rm full}
    =
    \begin{pmatrix}
        \widehat{H}_{\mathrm{red}}&0&0\\
        0&\widehat{\kappa}&0\\
        0&0&0
    \end{pmatrix},
\end{align}
where, by Lemma~\ref{lem:empirical_stationary}, $\widehat{H}_{\mathrm{red}}\prec0$ with probability tending to one, and by the empirical counterpart of \eqref{eq:kappa},
\begin{align}
    \widehat{\kappa}
    =\widehat{w}_{\mathrm{L}}\alpha(1-\alpha)
    \widehat{\Delta}_{n,R}.
\end{align}

(i) If $\widehat{\Delta}_{n,R}>0$, the splitting direction has positive curvature, and hence $\widehat{\theta}$ is a strict saddle.

(ii) If $\widehat{\Delta}_{n,R}<0$, the Hessian restricted to the four parameters $(x,h)$ is negative definite. Moreover, the empirical likelihood is constant along the family of stationary points $(\widehat{x},0,\alpha)$. For any closed interval contained in $(0,1)$ and containing $1/2$ in its interior, the transverse Hessian is uniformly negative definite along this family. By continuity and Taylor's theorem, the likelihood cannot increase under sufficiently small perturbations of $(x,h,\alpha)$ around $(\widehat{x},0,1/2)$. Thus, $\widehat{\theta}$ is a non-strict local maximum.

(iii) Suboptimality. We write the true density as
\begin{align}
    p^\star(y) = \frac{1}{3}\phi(y+R)+\frac{2}{3}p_{\pm}(y),
\end{align}
whereas the reduced density at $x_0=(-R,0,1/3)$ is
\begin{align}
    q_0(y)
    =\frac{1}{3}\phi(y+R)+\frac{2}{3}\phi(y).
\end{align}
To justify separation in the joint limit, we define
\begin{align}
    \zeta_R(X,Z)=\log\frac{p^\star(Y)}{q_0(Y)}
    -\mathbf{1}_{\{X\ne-R\}}\log\frac{p_{\pm}(Y)}{\phi(Y)}.
\end{align}
On $|Z|\leq R/8$, the density contributions from the opposite group, relative to those of the assigned group, are $O(e^{-cR^2})$, uniformly for $X\in\{-R,-a,a\}$. Indeed, the ratio of any opposite-group Gaussian density to the Gaussian density at the assigned center has this bound, by the separation of their means (the right group in $q_0$ has center zero). After factoring out the assigned group density in each mixture, the inequality $0\leq\log(1+s)\leq s$ for $s\geq0$ gives $|\zeta_R|=O(e^{-cR^2})$ on this event. On its complement, the Gaussian upper bounds and a lower bound by one positive-weight Gaussian in each density imply $|\zeta_R|\leq C(1+R^2+Z^2)$. The Gaussian tail bound and Cauchy-Schwarz therefore give $\mathbb{E}|\zeta_R(X,Z)|=o(1)$. By Markov's inequality, the empirical average of $|\zeta_R|$ is $o_{\mathbb{P}}(1)$ for any joint growth of $n$ and $R$. Consequently,
\begin{align}
    \frac{1}{n}\sum_{i=1}^n
    \log\frac{p^\star(Y_i)}{q_0(Y_i)}
    &=
    \frac{1}{n}\sum_{i=1}^n
    \mathbf{1}_{\{X_i\ne-R\}}
    \log\frac{p_{\pm}(Y_i)}{\phi(Y_i)}
    +o_{\mathbb{P}}(1).
\end{align}
The summands on the right have finite variance and expectation $\frac{2}{3} D_{\mathrm{KL}}(p_{\pm}\|\phi)$. Therefore, by the law of large numbers,
\begin{align}
    \frac{1}{n}\sum_{i=1}^n
    \log\frac{p^\star(Y_i)}{q_0(Y_i)}
    \xrightarrow{\mathbb{P}}
    \frac{2}{3} D_{\mathrm{KL}}(p_{\pm}\|\phi).
\end{align}
Furthermore, by~\eqref{eq:assigned_label_empirical_hessian} and~\eqref{eq:hessian_approximation}, together with Markov's inequality, $\sup_{x\in U} \|\nabla_x^2\widehat{\mathcal{L}}_{\mathrm{red}}(x)\|_{\mathrm{op}} = O_{\mathbb{P}}(1)$.
Since $\widehat{x}$ is an empirical stationary point,
Taylor's theorem gives
\begin{align}
    0 \leq \left| \widehat{\mathcal{L}}_{\mathrm{red}}(\widehat{x}) -\widehat{\mathcal{L}}_{\mathrm{red}}(x_0) \right| \leq \frac{1}{2}\|\widehat{x}-x_0\|^2 \sup_{x\in U} \|\nabla_x^2\widehat{\mathcal{L}}_{\mathrm{red}}(x)\|_{\mathrm{op}} = o_{\mathbb{P}}(1),
\end{align}
where the last equality follows from~\eqref{eq:betaR} and~\eqref{eq:rootn}.
Consequently,
\begin{align}
    \frac{1}{n}\sum_{i=1}^n    \log\frac{q_{\widehat{\theta}}(Y_i)}{q_0(Y_i)} = o_{\mathbb{P}}(1).
\end{align}

Combining these two relations establishes \eqref{eq:subopt}. Since $a>0$, we have $p_{\pm}\ne\phi$, and hence $ D_{\mathrm{KL}}(p_{\pm}\|\phi)>0$. Thus, $\widehat{\theta}$ is suboptimal with probability tending to one.

\end{proof}

\subsection{Proof of Theorem~\ref{thm:finite}}

By Lemma~\ref{lem:empirical_stationary}, the reduced empirical likelihood admits a stationary point $\widehat{x}$ with probability tending to one.
By Lemma~\ref{lem:empirical_local_maxima}, the corresponding duplicated configuration is suboptimal with probability tending to one, and its local geometry is determined by the sign of $\widehat{\Delta}_{n,R}$.
By Lemma~\ref{lem:gap_fluctuations},
$\sqrt n(\widehat{\Delta}_{n,R}-\Delta_R) \Rightarrow\mathcal{N}(0,6)$.

If $n\Delta_R^2\to c<\infty$, then $\sqrt n\Delta_R\to\sqrt c$, and consequently, $\sqrt n\widehat{\Delta}_{n,R} \Rightarrow\mathcal{N}(\sqrt c,6)$. It follows that
\begin{align}
    \mathbb{P}(\widehat{\Delta}_{n,R}<0)
    \longrightarrow
    \Phi\left(-\sqrt{c/6}\right).
\end{align}
Moreover, the probability that $\widehat{\Delta}_{n,R}=0$ tends to zero. If $n\Delta_R^2\to\infty$, then $\sqrt n\Delta_R\to\infty$. Since $\sqrt n(\widehat{\Delta}_{n,R}-\Delta_R)$ is bounded in probability, $\mathbb{P}(\widehat{\Delta}_{n,R}\leq0)\to 0$. Combining these results with Lemma~\ref{lem:empirical_local_maxima} establishes the second part of the theorem.

\section{Numerical details}\label{app:experiments}

\paragraph{Population EM dynamics and profile likelihoods (Figure~\ref{fig:1}).} We consider the three-component Gaussian mixture in~\eqref{eq:motivating_example} with $R=7$ and $a=1$. Population expectations are evaluated using 320-point Gauss-Hermite quadrature in the centered coordinates of each of the three true Gaussian components. The suboptimal fixed-weight stationary means are obtained by numerically solving the mean stationarity equations, initialized at $(-7.309,-6.589,0.024)$. 

For Figure~\ref{fig:1}(a), population EM is initialized at this fixed-weight stationary point with uniform weights. Both means and weights are subsequently updated according to~\eqref{eq:em}. At each iteration, the component responsibilities are evaluated using a numerically stabilized log-sum-exp implementation. 
For Figures~\ref{fig:1}(b) and (c), we construct the suboptimal free-weight stationary configuration by numerically solving the reduced two-component population problem and duplicating its left component, as described in Section~\ref{sec:limitations}. The two coincident fitted means are then perturbed symmetrically, yielding the initial means
\begin{align}
    \boldsymbol{\mu}^{(0)} = \left(\mu_{\mathrm{L}}-\frac{h_0}{2}, \mu_{\mathrm{L}}+\frac{h_0}{2}, \mu_{\mathrm{R}} \right), \qquad h_0=0.01,
\end{align}
while the initial weights are set to $\boldsymbol{\pi}^{(0)}=(1/3,1/3,1/3)$. 

The two-dimensional profile log-likelihood in Figure~\ref{fig:1}(b) is computed by fixing the mean and weight of the relocating component and numerically optimizing the remaining parameters subject to ordered means. The fixed- and free-weight one-dimensional profiles in Figure~\ref{fig:1}(c) are computed analogously by fixing the relocating mean, with the weights either fixed at their true values or freely optimized over the probability simplex. All profiles are evaluated using multistart constrained optimization with analytic gradients.
The EM trajectory overlaid in Figure~\ref{fig:1}(b) and the corresponding log-likelihood in Figure~\ref{fig:1}(c) are obtained from the actual population EM iterations. All log-likelihood gains are measured relative to the suboptimal fixed-weight local maximum, $\mathcal{L}_0 = \mathcal{L}\left( \boldsymbol{\mu}_{\mathrm{bad}}, (1/3,1/3,1/3) \right)$.

\paragraph{Population instability gap
(Figure~\ref{fig:numerics}(a)).}
For $R\in\{6,7,8,9,10,12,14,16,18,20\}$ and $a=1$, the instability gap is evaluated using adaptive quadrature of the overlap corrections in~\eqref{eq:overlap_integral}, together with the centering correction in~\eqref{eq:overlap_moments}. Breakpoints are placed near the crossover and its $O(1/D)$ boundary layer. This avoids numerical cancellation associated with directly evaluating $\lambda_R-1$.

\paragraph{Local EM amplification (Figure~\ref{fig:numerics}(b)).} For $R\in\{6,7,8,9\}$ and $a=1$, population expectations are evaluated using 400-point Gauss-Legendre quadrature on $[-13,13]$ in the centered coordinates of each true Gaussian component.
Population EM is initialized at the suboptimal stationary configuration with the two coincident means perturbed symmetrically by an initial separation $h_0=0.015\sqrt{\Delta_R}$. Specifically, the initial parameters are
\begin{align}
    \boldsymbol{\mu}^{(0)}
    &= \left( \mu_{\mathrm{L}}-\frac{h_0}{2}, \mu_{\mathrm{L}}+\frac{h_0}{2},  \mu_{\mathrm{R}} \right),\\
    \boldsymbol{\pi}^{(0)}
    &=
    \left( \frac{w_{\mathrm{L}}}{2}, \frac{w_{\mathrm{L}}}{2}, 1-w_{\mathrm{L}} \right).
\end{align}
Both means and weights are subsequently updated by population EM, for up to $\lceil 4/\Delta_R\rceil$ iterations.
We record the separation between the two initially nearly coincident means, $ h_t=\mu_2^{(t)}-\mu_1^{(t)}$, and plot the logarithmic amplification $\log(h_t/h_0)$ against the rescaled iteration index $s=t\Delta_R$. The numerical trajectories are obtained from the full nonlinear population EM updates, rather than from the linearized dynamics. 

\paragraph{Finite-sample local maxima (Figure~\ref{fig:numerics}(c)).} We consider the three-component Gaussian mixture with $R\in\{7,8,9\}$ and $a=1$. For each separation and target scaling parameter $c\in\{0.15,0.5,1.5,4,9\}$, the sample size is chosen as $ n= \operatorname{round}( c/\Delta_R^2 )$. For each of the 15 configurations, we generate 1,000 independent datasets, yielding a total of 15,000 Monte Carlo trials. For each dataset, the reduced empirical EM solver is initialized at the population reduced solution and run for at most 180 iterations, terminating when the maximum parameter change is below $2\times10^{-10}$. We verify convergence of the reduced solver and negative definiteness of the reduced Hessian. For the successfully computed reduced stationary points, we evaluate the empirical instability gap $\widehat{\Delta}_{n,R}$ using~\eqref{eq:emp-gap}. The error bars represent pointwise $95\%$ confidence
intervals for the observed binomial proportions.

The duplicated empirical stationary configuration is classified as a suboptimal local maximum if the reduced solver converges the reduced Hessian is negative definite, the empirical instability gap is negative, and the true parameters attain a strictly higher empirical log-likelihood.
For each configuration, we report the fraction of datasets classified as suboptimal local maxima. The observed frequencies are compared with the asymptotic prediction $\Phi\left(-\sqrt{n\Delta_R^2/6}\right)$, where $\Phi$ denotes the standard Gaussian cumulative distribution function.